%% file: main.tex
\documentclass{article}
\usepackage{iclr2027_conference,times}

\usepackage[T1]{fontenc}
\usepackage[utf8]{inputenc}
\usepackage{booktabs}
\usepackage{graphicx}
\usepackage{wrapfig}
\usepackage{amsmath}
\usepackage{amssymb}
\usepackage{microtype}
\usepackage{needspace}
\usepackage{fvextra}
\usepackage{xcolor}
\usepackage[hidelinks]{hyperref}
\usepackage{url}
\usepackage[capitalise,nameinlink,noabbrev]{cleveref}

\newcommand{\method}{\textsc{EchoAlign}}
\newcommand{\joint}{\textsc{Joint}}
\newcommand{\fuse}{\textsc{Fuse}}
\newcommand{\refinemix}{\textsc{Refine+Mix}}

\newcommand{\result}[2]{\ensuremath{#1}\,{\footnotesize$\pm #2$}}
\newcommand{\bestresult}[2]{\ensuremath{\mathbf{#1}}\,{\footnotesize$\pm #2$}}

\title{EchoAlign: Learning Personalized Style from Parts to Whole}
\author{Lyucheng Wu$^{1}$, Yanjun Fu$^{2}$, Li jing$^{2}$, Yang Liu$^{2}$, Bryan Hooi$^{1}$, Guanjun Jiang$^{2}$ \\ $^{1}$National University of Singapore \\ $^{2}$Alibaba Group}
\hypersetup{pdftitle={EchoAlign: Learning Personalized Style from Parts to Whole},pdfauthor={}}

\iclrfinalcopy

\begin{document}
\maketitle
\lhead{Preprint}

\input{sections/00_abstract}
\input{sections/01_introduction}
\input{sections/02_related_work}
\input{sections/03_method}
\input{sections/04_experiments}
\input{sections/05_discussion}

\clearpage
\input{sections/07_statements}

\bibliographystyle{iclr2027_conference}
\bibliography{references}

\clearpage
\appendix
\input{sections/appendix}

\clearpage
\input{sections/online_daily}

\end{document}

%% file: sections/00_abstract.tex
\begin{abstract}
Users differ in how they prefer responses to be expressed, including their
desired levels of style attributes such as formality and concision.
Supporting diverse style preferences in production calls for adaptation
from limited preference data and compact personalization parameters
alongside a shared model.
We introduce \method{}, a family of two-stage preference-learning methods
that progressively encode personalized style guidance into a compact soft
prompt while keeping the language-model backbone frozen.
The first stage uses attribute-level preference pairs to train dedicated
prompt segments, giving each segment a focused learning objective.
The second stage uses overall-style preference pairs to adapt their
combination so that they jointly guide generation according to the user's
complete style preference.
Each complete style preference has a separately learned prompt whose
256 token embeddings can be precomputed for reuse across questions,
supporting pluggable personalization with shared model weights.
Using approximately 100 preference pairs per profile, \method{} achieves
relative improvements in style alignment of 55.8--62.5\% over unadapted
base models and 2.9--11.3\% over the strongest tested LoRA baselines
across three backbones.
We further apply \method{} to personalized message generation in
production, where a randomized A/B test shows a 6.49\% relative increase
in click-through rate. This real-user behavioral feedback suggests
improved satisfaction with the generated messages.
\end{abstract}

%% file: sections/01_introduction.tex
\section{Introduction}
\label{sec:introduction}

Adapting an assistant's response style to individual preferences can
improve user satisfaction.
For example, users asking the same question may prefer a brief,
direct reply or a detailed explanation.
These preferences interact: even a short reply may need to be warm and
creative.
Supporting this diversity calls for compact style guidance that can be
learned from limited preference data and reused across questions with a
shared model.

We introduce \method{}, a family of two-stage preference-learning methods
that progressively encode personalized style guidance into a compact soft
prompt---a short sequence of additional input embeddings
\citep{lester2021power}.
The first stage uses attribute-level preference pairs to learn dedicated
prompt segments.
Each segment has a focused learning objective and can be trained
independently of the other learned segments. This decoupled design
provides an engineering benefit: the saved segments form a reusable
initialization for different second-stage adaptations, without
repeating attribute learning.
The second stage uses overall-style preference pairs to adapt their
concatenation to the user's complete style preference.
Training thus progresses \emph{from parts to whole}, from individual
attributes to the overall response style, while the language-model
backbone remains frozen.

During attribute learning, only the designated segment is updated;
the remaining segments stay at their neutral initialization.
Concatenating the learned segments changes this context: each now guides
generation alongside segments trained for other attributes of the same
style preference.
The second stage trains under this combined prompt to learn how the
segments jointly guide generation toward the user's overall style preference.
The choice of trainable parameters and preference data in this stage
defines a variant of \method{}.
We focus on two variants: \fuse{} learns a transformation of fixed
segments, while \refinemix{} refines their embeddings with both
attribute-level and overall-style supervision.
Both stages use direct preference optimization (DPO)
\citep{rafailov2023direct}; \cref{sec:method} details the procedure.

\begin{figure}[!t]
  \centering
  \includegraphics[width=\textwidth]{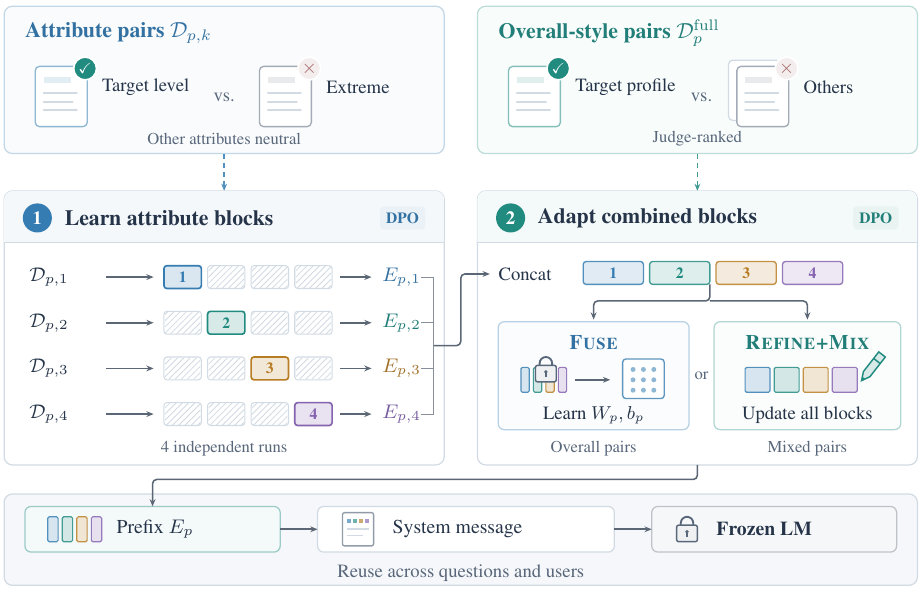}
  \caption{\method{} learns a prefix for each complete style profile.
  Attribute-level pairs train designated blocks; overall-style preferences
  adapt their concatenation. The two illustrated members, \fuse{} and
  \refinemix{}, transform fixed blocks or refine the embeddings.
  Colored blocks are learned; hatched blocks stay at neutral initialization.
  The effective prefix can be precomputed for reuse with a frozen backbone.}
  \label{fig:method-pipeline}
\end{figure}

We train a separate prompt for each complete style preference, allowing
independent updates without changing other prompts or the shared model.
Each learned prompt contains 256 token embeddings
(\cref{fig:method-pipeline}).
The prompt is reused across questions and by users sharing that preference.
At inference, these embeddings replace the input embeddings at fixed positions
within the system message.
This compact input representation supports pluggable personalization:
the prefix can be precomputed once per profile, and requests with different
style preferences can share an inference batch with the same model weights
(\cref{sec:inference-cost}).

We define a complete style preference by one target level for each of four
attributes---formality, concision, warmth, and creativity---with five levels
per attribute.
We evaluate all $5^4=625$ trained combinations on 17 held-out questions
across three backbones and three seeds.
\method{} learns from approximately 100 preference pairs per complete
style preference, using the same training corpus as the LoRA baselines.
With \fuse{} on Qwen and Llama and \refinemix{} on Ministral,
mean overall style fit improves by 0.69 points (11.3\%),
0.31 points (5.0\%), and 0.18 points (2.9\%), respectively,
over the strongest tested
profile-prompted LoRA baselines (\cref{tab:main-results}).
We further evaluate personalized message generation in production,
where a randomized A/B test of a
\refinemix{} routing policy raises impression-based click-through rate
by 6.49\% over explicit style prompting (\cref{tab:online-ab}).

\Needspace{7\baselineskip}
Our contributions are threefold:
\begin{itemize}
    \item We develop a two-stage method family that encodes personalized
    style guidance into compact, reusable input prompts. Preference data
    at two granularities first train dedicated attribute segments and then
    adapt their combination to the complete style preference
    (\cref{sec:method}).
    \item We systematically compare five family members with LoRA and
    direct prefix training across all 625 profiles and three backbones,
    and use controlled ablations and attribute analyses to examine
    adaptation choices and their limitations
    (\cref{sec:main-results,sec:design-value,sec:dimension-specific-control}).
    \item We complement offline style evaluation with external model
    judges and a randomized production A/B test reporting improved
    real-user click engagement
    (\cref{sec:evaluator-validation,sec:online-ab}).
\end{itemize}

%% file: sections/02_related_work.tex
\section{Related Work}
\label{sec:related-work}

\paragraph{Personalization.}
\label{sec:related-personalization}
LaMP conditions outputs on retrieved user histories \citep{salemi2024lamp};
P-RLHF learns user representations and personalized policies from individual
feedback \citep{li2024personalized}. Shared low-rank adaptation also captures
common structure in personalized reward models \citep{liu2025shared}.
CLaP uses Latent DPO for efficient preference adaptation
\citep{zhang2025disentangling}. We take an explicit style profile as given and learn reusable
guidance from teacher-generated preferences; users with the same profile
share a prefix. PRISM-X evaluates personalized fine-tuning with real and
simulated users \citep{kirk2026prismx}; we similarly distinguish automated
evaluation from observed user behavior, using production clicks as the latter.

\paragraph{Parameter-efficient adaptation.}
\label{sec:related-adaptation}
Prefix-tuning learns continuous layer activations \citep{li2021prefix},
prompt tuning learns input embeddings \citep{lester2021power}, and LoRA
learns low-rank weight updates \citep{hu2022lora}.
Our representation follows input-level prompt tuning.
AdapterFusion separately trains task adapters before learning their
composition \citep{pfeiffer2021adapterfusion}; we organize attribute-level
and overall-style DPO supervision within each profile.

\paragraph{Multi-attribute control.}
\label{sec:related-style-control}
SteerLM conditions supervised fine-tuning on response attributes
\citep{dong2023steerlm}, while Janus trains a shared model on textual
system messages and tests unseen preference descriptions
\citep{lee2024aligning}. Personalized Soups learns preference-specific
policies with PPO and averages their parameters, using three binary
dimensions in its LoRA experiments \citep{jang2023personalizedsoups}.
MAGIC uses disentangled counterfactual augmentation \citep{liu2024magic}.

\paragraph{Composing attribute prompts.}
Tailor learns single-attribute prompts and addresses their concatenation
mismatch with masking, re-indexed positions, or a trained prompt connector
\citep{yang2023tailor}. It is the closest architectural precedent for our
parts-to-whole design. \method{} studies a preference-learning family:
attribute-level DPO trains designated input blocks, and overall-style DPO
adapts an affine map, the embeddings, or both, with overall-style or mixed
supervision.
Each complete profile is trained separately, across four five-level
attributes. Our experiments compare five instantiations with direct prefix
training and per-profile LoRA; they do not test Tailor's unseen-combination
capability or establish superiority over policy merging and shared
profile-conditioned models.

%% file: sections/03_method.tex
\section{Method}
\label{sec:method}

\begin{figure}[!t]
  \centering
  \includegraphics[width=\linewidth]{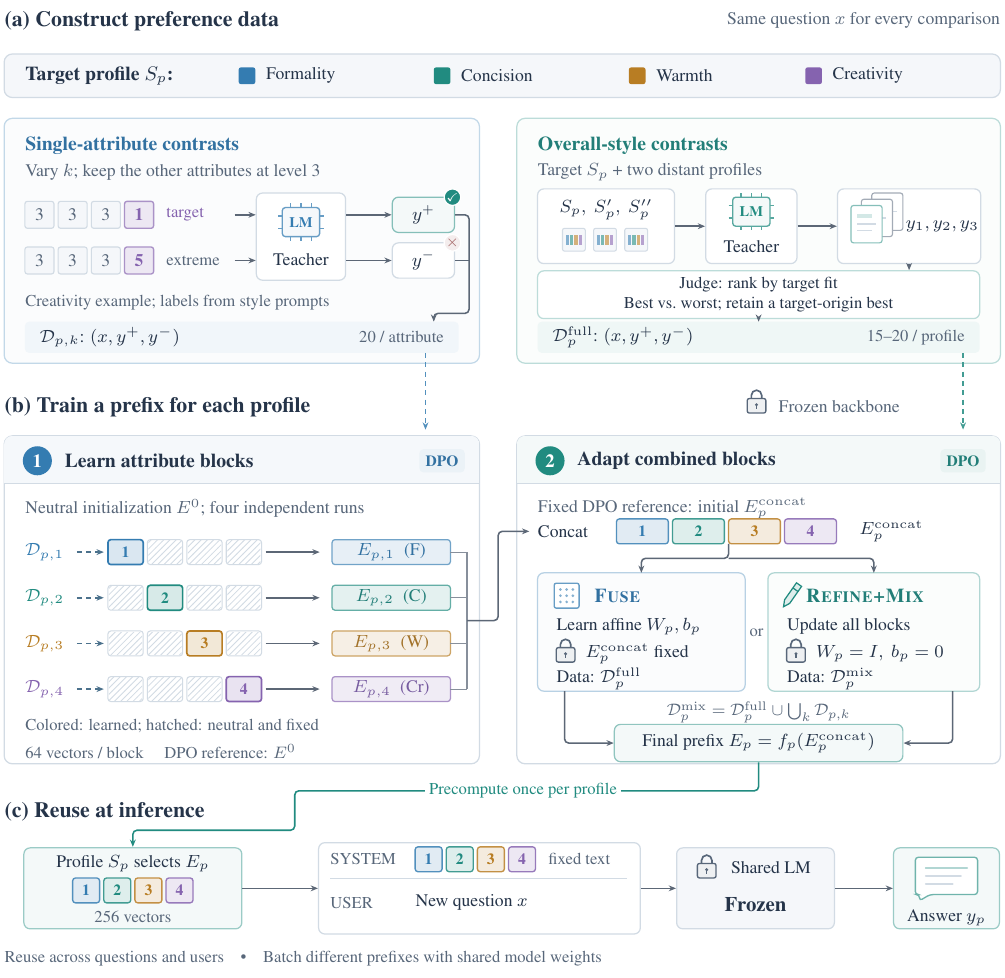}
  \caption{\method{} pipeline. (a) A teacher generates responses to the
  same question under contrasting style conditions. Attribute-pair labels
  follow the generation prompts; overall-style pairs are ranked by a judge
  and filtered to retain a target-style winner. (b) DPO first trains four
  attribute blocks separately, then adapts their combination; \fuse{} and
  \refinemix{} illustrate two family members. Colors identify attributes; hatching marks blocks fixed
  at neutral initialization. Dashed arrows supply preference data; solid
  arrows show the workflow. The backbone remains frozen throughout.
  (c) At inference, the prefix prepared for the requested profile is
  injected into the system-message embeddings and reused across questions.}
  \label{fig:method-pipeline-detailed}
\end{figure}

\method{} defines a family of methods that learn attribute-specific prompt
blocks and then adapt their combination using overall-style preferences
(\cref{fig:method-pipeline-detailed}). All members keep the backbone frozen and
share Stage 1; Stage 2 varies the updated parameters and supervision.

\subsection{Problem Definition}
\label{sec:problem-setting}
\label{sec:problem-formulation}
\label{sec:attribute-basis}
\label{sec:style-challenges}

We represent a user's style preferences by $S_p\in\{1,\ldots,5\}^4$,
whose coordinates specify target intensities for formality, concision,
warmth, and creativity; $p$ indexes the 625 combinations.
Each level specifies an attribute's intensity rather than response quality;
\cref{app:profile-mapping} gives the attribute choices and level anchors.
Given a question $x$ and $S_p$, the goal is to generate a response $y_p$
that answers $x$ appropriately and matches the requested style.

\subsection{Stage 1: Learning Individual Style Attributes}
\label{sec:stage-one}
\label{sec:preference-data-construction}
\label{sec:preference-optimization}

We divide the prefix into four embedding blocks $E_{p,k}$, one for each
style attribute $k$.
We initialize these blocks from token embeddings of a neutral style
description (\cref{app:backbone-configurations}), yielding the initial
prefix $E^0$.
Each block is trained to guide its dimension toward the requested intensity.

For attribute $k$, the teacher answers the same question at the intensity
specified by $S_p$ and at a contrasting extreme.
The other attributes remain neutral.
The resulting preference pairs form $\mathcal D_{p,k}$, with the target-level response preferred.
The construction rules are specified in \cref{app:preference-data}, with
an example in \cref{fig:method-pipeline-detailed}a.

When learning attribute $k$, we update only $E_{p,k}$ and keep the other
three blocks at their neutral initialization.
We denote the full prefix used in this run by $\widetilde E_{p,k}$.
We use DPO \citep{rafailov2023direct} to favor the preferred response $y^+$
over the rejected response $y^-$, relative to a fixed reference:
\begin{equation}
\mathcal L(E_{p,k};\mathcal D_{p,k})
=-\mathbb E_{(x,y^+,y^-)\sim\mathcal D_{p,k}}
\log\sigma\!\left(\beta\left[
\log\frac{\pi(y^+\mid x,\widetilde E_{p,k})}{\pi(y^+\mid x,E^0)}
-\log\frac{\pi(y^-\mid x,\widetilde E_{p,k})}{\pi(y^-\mid x,E^0)}
\right]\right).
\label{eq:echoalign-dpo}
\end{equation}

Here $\pi$ is the frozen backbone, $\sigma$ is the logistic sigmoid, and
$\beta$ is the DPO coefficient.
Log probabilities include only response tokens.
After learning all four attributes, we concatenate their trained blocks
as $E_p^{\mathrm{concat}}=[E_{p,1};\ldots;E_{p,4}]$.
We train and save these blocks separately for each style profile; their
concatenation can initialize multiple Stage 2 variants.
This provides an attribute-level training interface.
\Cref{sec:grouping-controls} tests its score contribution against alternative
training organizations; \cref{app:training-details} gives the main-table settings.

\subsection{Stage 2: Learning to Combine Style Attributes}
\label{sec:stage-two}
\label{sec:fusion-refinement}
\label{sec:training-variants}
\label{sec:training-mixtures}

Stage 2 adapts the separately learned blocks to guide generation jointly
under $S_p$, writing $E_p=f_p(E_p^{\mathrm{concat}})$.
Family members update an affine transformation, the embeddings, or both,
using overall-style pairs alone or a mixture with attribute-level pairs.

All members reuse \cref{eq:echoalign-dpo} with $E_p$ as the input prefix
and their respective Stage 2 data.
The reference $E_p^{\mathrm{ref}}$ stays fixed at the initial $E_p^{\mathrm{concat}}$.
A judge ranks teacher responses generated under $S_p$ and two distant
style profiles by how well they express the target style.
We retain pairs whose preferred response was generated under $S_p$,
forming $\mathcal D_p^{\mathrm{full}}$ (\cref{app:preference-data}).

\fuse{} keeps the embedding blocks fixed and learns an affine transformation,
$f_p(E_p^{\mathrm{concat}})=E_p^{\mathrm{concat}}W_p^{\mathsf T}+\mathbf 1 b_p^{\mathsf T}$.
The same $W_p,b_p$ apply at every prefix position and are initialized to
$W_p=I,b_p=0$.
Here $W_p$ is square in the embedding dimension and $b_p$ is a bias vector.
Training on $\mathcal D_p^{\mathrm{full}}$ adjusts how the fixed embeddings
jointly guide the response.

\refinemix{} realizes $f_p$ by directly refining all four embedding blocks
in $E_p^{\mathrm{concat}}$ through preference optimization.
The refined embeddings form $E_p$, with the affine parameters fixed at
$W_p=I,b_p=0$.
We form $\mathcal D_p^{\mathrm{mix}}$ by pooling
$\mathcal D_p^{\mathrm{full}}$ with all four attribute pair sets and
shuffling the combined pairs.
This keeps individual attribute requirements in the training objective
while the embeddings learn to work together.

These two members illustrate distinct adaptation choices. We also test
\textsc{Refine}, which updates the embeddings using only
$\mathcal D_p^{\mathrm{full}}$; \joint{}, which updates both the embeddings
and affine map on that data; and \textsc{Joint+Mix}, which updates both
on $\mathcal D_p^{\mathrm{mix}}$.
\Cref{tab:training-variants} lists all five tested members alongside
\textsc{Concat} (stopping after Stage 1) and \textsc{MonoSP} (direct
mixed-data prefix training from $E^0$) as training controls.

\subsection{Inference}
\label{sec:inference-cost}

The final 256-vector prefix $E_p$ is independent of the query and can be
precomputed once per profile. We inject it into the system-message
embeddings for questions and users selecting $S_p$. Generation needs no
target-profile text, reference pass, or further optimization.
The current loader retains the blocks and affine parameters from training;
the compact prefix is the equivalent effective representation
(\cref{app:deployment-state}). Different profiles share the same frozen
backbone, making mixed-profile batching possible at the input level;
we do not benchmark its throughput here.

%% file: sections/04_experiments.tex
\section{Experiments}
\label{sec:experiments}

We evaluate whether \method{} improves style alignment with limited
preference data, how its variants differ, and how responses track the
requested attributes. External judges assess the reliability of the
offline comparisons, and a randomized deployment tests practical value
through real-user feedback.

\subsection{Experimental Setup}
\label{sec:experimental-setup}
\label{sec:data-preparation}

\paragraph{Data and evaluation scope.}
We evaluate all 625 style profiles on 17 held-out questions spanning eight
everyday scenario categories. The 20 training questions are textually
disjoint but cover overlapping domains (\cref{app:questions}).
A commercial closed-source LLM generates approximately 100 preference
pairs per profile using the attribute-level and overall-style procedures
in \cref{sec:stage-one,sec:stage-two}. Each profile is trained separately;
evaluation measures generalization to new questions for these trained
profiles. \Cref{app:preference-data,app:training-details} give the data
construction and training settings.

\paragraph{Models and baselines.}
We use Qwen2.5-7B-Instruct, Meta-Llama-3.1-8B-Instruct, and Ministral-3-8B.
\Cref{tab:main-results} groups comparisons into prompting and retrieval,
per-profile LoRA, our five family members, and prefix-training controls.
Base receives no style profile; ProfilePrompt (PP) supplies one as text;
ICL-All uses all demonstrations, and ICL-RAG retrieves the top two.
UserLoRA-r\{4,8,16\} omits profile text, whereas PP+LoRA-r\{4,8,16\}
includes it.
In the main comparison, trained methods draw on the same preference corpus
and use the same training-EMA checkpoint-selection rule, with
method-specific optimization schedules.
The comparison covers independently learned profile parameters; jointly
trained profile-conditioned adapters are outside its scope.
\Cref{app:lora-longer-schedule} reports a longer-training check for LoRA.

\paragraph{Evaluation.}
We measure style alignment using the judge's overall 0--10 style-fit
score under a shared rubric. We report mean $\pm$ sample SD over three
seeds and rule-detected collapse rates. Collapsed answers receive zero;
\cref{app:scoring-rubric,app:failure-handling} give the scoring and
failure-handling protocols.
Full-625 gives equal weight to every profile. Top-64 weights 64 common
profiles by their inferred frequencies among 12,488 users, covering
approximately 95\% of users retained after confidence filtering
(\cref{app:statistical-procedures}).
The same commercial LLM generates preference data and judges outputs;
\cref{sec:evaluator-validation} checks the comparisons with external
judges and distinguishes style alignment from overall answer preference.

\subsection{Main Results: Style Alignment}
\label{sec:main-results}

Several \method{} variants outperform the strongest tested
profile-prompted LoRA baseline on each backbone
(\cref{tab:main-results}). The same \textsc{Refine} variant improves
the Full-625 mean by 9.7\%, 3.8\%, and 1.4\% on Qwen, Llama, and
Ministral, respectively. Thus, the family's gains extend beyond the
two representative variants discussed below.

\begin{table}[!t]
  \centering
  \caption{Style-alignment scores, mean $\pm$ sample SD over
  three seeds. Full-625 is the grid mean; Top-64 uses retained-user
  frequency weights.
  Bold marks representative \fuse{} or \refinemix{} results, selected by
  the higher Full-625 mean per backbone; $\bigstar$ marks the two highest means
  in each score column, not statistical significance.
  The final column gives rule-detected Full-625 collapse percentages
  in Qwen / Llama / Ministral order;
  collapsed answers score zero.}
  \label{tab:main-results}
  \scriptsize
  \renewcommand{\result}[2]{$#1\!\pm\!#2\phantom{^{\bigstar}}$}
  \renewcommand{\bestresult}[2]{$\mathbf{#1}\!\pm\!#2\phantom{^{\bigstar}}$}
  \newcommand{\topresult}[2]{$#1\!\pm\!#2^{\bigstar}$}
  \newcommand{\topbestresult}[2]{$\mathbf{#1}\!\pm\!#2^{\bigstar}$}
  \setlength{\tabcolsep}{2.3pt}
  \renewcommand{\arraystretch}{1.12}
  \begin{tabular*}{\linewidth}{@{\extracolsep{\fill}}lccccccc@{}}
    \toprule
    & \multicolumn{2}{c}{\textbf{Qwen2.5-7B}} & \multicolumn{2}{c}{\textbf{Llama-3.1-8B}}
    & \multicolumn{2}{c}{\textbf{Ministral-3-8B}} & \textbf{Rule-detected} \\
    \cmidrule(lr){2-3}\cmidrule(lr){4-5}\cmidrule(lr){6-7}
    \textbf{Method} & \textbf{Full-625} $\uparrow$ & \textbf{Top-64} $\uparrow$ & \textbf{Full-625} $\uparrow$ & \textbf{Top-64} $\uparrow$ & \textbf{Full-625} $\uparrow$ & \textbf{Top-64} $\uparrow$ & \textbf{collapse (\%)} $\downarrow$ \\
    \midrule
    \multicolumn{8}{@{}l}{\emph{Prompting and retrieval}} \\
    Base\textsuperscript{\ensuremath{\dagger}} & \result{4.17}{0.04} & \result{3.87}{0.01} & \result{4.17}{0.02} & \result{3.89}{0.03} & \result{3.98}{0.00} & \result{3.55}{0.00} & 0.00 / 0.00 / 0.00 \\
    ProfilePrompt & \result{5.20}{0.03} & \result{5.87}{0.07} & \result{5.41}{0.03} & \result{5.07}{0.08} & \result{5.10}{0.00} & \result{4.81}{0.01} & 0.00 / 0.00 / 0.00 \\
    ICL-All & \result{5.35}{0.01} & \result{5.12}{0.01} & \result{5.09}{0.02} & \result{4.44}{0.01} & \result{5.74}{0.00} & \result{4.87}{0.01} & 0.00 / 0.00 / 0.00 \\
    ICL-RAG & \result{5.55}{0.02} & \result{5.29}{0.06} & \result{5.46}{0.02} & \result{4.86}{0.04} & \result{5.48}{0.00} & \result{4.83}{0.01} & 0.00 / 0.00 / 0.00 \\
    \midrule
    \multicolumn{8}{@{}l}{\emph{Per-profile LoRA}} \\
    UserLoRA-r4 & \result{4.97}{0.02} & \result{4.70}{0.05} & \result{5.03}{0.02} & \result{4.62}{0.06} & \result{4.77}{0.01} & \result{4.15}{0.02} & 0.00 / 0.00 / 0.00 \\
    UserLoRA-r8 & \result{5.01}{0.02} & \result{4.73}{0.07} & \result{5.09}{0.02} & \result{4.71}{0.07} & \result{4.84}{0.01} & \result{4.22}{0.02} & 0.00 / 0.00 / 0.00 \\
    UserLoRA-r16 & \result{5.03}{0.01} & \result{4.71}{0.06} & \result{5.14}{0.03} & \result{4.81}{0.04} & \result{4.89}{0.00} & \result{4.35}{0.08} & 0.00 / 0.01 / 0.00 \\
    PP+LoRA-r4 & \result{6.07}{0.07} & \result{6.12}{0.11} & \result{6.18}{0.05} & \result{5.84}{0.08} & \result{6.10}{0.01} & \result{5.94}{0.07} & 0.00 / 0.00 / 0.00 \\
    PP+LoRA-r8 & \result{6.08}{0.07} & \result{6.09}{0.11} & \result{6.18}{0.06} & \result{5.70}{0.06} & \result{6.10}{0.00} & \result{5.87}{0.05} & 0.00 / 0.00 / 0.00 \\
    PP+LoRA-r16 & \result{6.09}{0.08} & \result{6.07}{0.11} & \result{6.16}{0.05} & \result{5.70}{0.06} & \result{6.11}{0.01} & \result{6.06}{0.03} & 0.00 / 0.00 / 0.00 \\
    \midrule
    \multicolumn{8}{@{}l}{\emph{EchoAlign family: five tested members}} \\
    \fuse{} & \topbestresult{6.77}{0.02} & \bestresult{6.85}{0.03} & \topbestresult{6.49}{0.02} & \topbestresult{5.87}{0.21} & \result{5.09}{0.01} & \result{4.48}{0.20} & 0.00 / 0.12 / 23.09 \\
    \refinemix{} & \result{6.47}{0.04} & \result{6.66}{0.10} & \result{6.06}{0.02} & \result{5.43}{0.05} & \topbestresult{6.29}{0.00} & \topbestresult{6.55}{0.12} & 0.00 / 0.00 / 0.21 \\
    \joint{} & \topresult{6.78}{0.02} & \topresult{6.88}{0.05} & \topresult{6.51}{0.02} & \result{5.78}{0.17} & \result{5.39}{0.04} & \result{4.63}{0.18} & 0.00 / 0.06 / 18.95 \\
    \textsc{Refine} & \result{6.68}{0.03} & \topresult{6.94}{0.07} & \result{6.42}{0.01} & \result{5.78}{0.08} & \topresult{6.20}{0.01} & \result{5.85}{0.34} & 0.00 / 0.10 / 2.66 \\
    \textsc{Joint+Mix} & \result{6.41}{0.05} & \result{6.44}{0.10} & \result{6.03}{0.03} & \result{5.62}{0.05} & \result{6.11}{0.01} & \result{6.19}{0.07} & 0.00 / 0.03 / 3.09 \\
    \midrule
    \multicolumn{8}{@{}l}{\emph{Prefix-training controls}} \\
    \textsc{Concat} & \result{6.03}{0.04} & \result{6.76}{0.07} & \result{6.04}{0.01} & \result{5.57}{0.07} & \result{6.10}{0.01} & \result{6.17}{0.11} & 0.00 / 0.00 / 0.03 \\
    \textsc{MonoSP} & \result{6.16}{0.06} & \result{6.17}{0.19} & \result{6.20}{0.01} & \topresult{5.92}{0.07} & \result{6.18}{0.01} & \topresult{6.21}{0.03} & 0.00 / 0.00 / 0.00 \\
    \bottomrule
  \end{tabular*}
  \par\vspace{3pt}
  {\footnotesize\raggedright PP: ProfilePrompt. \textsuperscript{\ensuremath{\dagger}}Base profile mapping is inferred;
  see \cref{app:statistical-procedures}. Differences are computed before rounding.\par}
\end{table}

\paragraph{Overall alignment.}
With \fuse{} on Qwen and Llama and \refinemix{} on Ministral,
the gains over the strongest tested PP+LoRA baseline are
0.69 points (11.3\%), 0.31 points (5.0\%), and 0.18 points (2.9\%),
respectively. All three advantages hold in every seed.
These members also exceed direct prefix training (\textsc{MonoSP}) by
0.61, 0.29, and 0.11 points.

\paragraph{Alignment under user-frequency weighting.}
The advantage persists on Top-64 for Qwen \fuse{} and Ministral
\refinemix{}, which score 6.85 and 6.55 versus 6.12 and 6.06 for
their strongest PP+LoRA baselines. Both advantages hold in every seed.
Llama shows a stronger dependence on training seed. In seed 42,
\fuse{} reaches 6.11, exceeding both PP+LoRA-r4 (5.75) and
\textsc{MonoSP} (5.85) by 6.4\% and 4.6\%, respectively.
Its scores fall to 5.78 and 5.72 in seeds 43 and 44, giving a
three-seed mean of $5.87\pm0.21$, close to PP+LoRA-r4's
$5.84\pm0.08$ and below \textsc{MonoSP}'s $5.92\pm0.07$.
Much of this variation comes from degraded responses on one frequent
profile; \cref{sec:collapse-seeds} traces its
effect on the weighted result.

\paragraph{Adaptation strategies across backbones.}
The preferred way to combine learned attributes depends on the backbone.
On Qwen and Llama, transforming fixed segments (\fuse{}) captures most
of the improvement over \textsc{Concat}; additionally updating the
embeddings (\joint{}) brings little further gain. On Ministral,
refining the embeddings with mixed supervision (\refinemix{}) achieves
higher alignment and fewer collapsed responses than \fuse{}.
These results motivate the method-family design, with different
adaptation strategies suited to different backbones. The matched
controls in \cref{sec:grouping-controls} examine individual design
choices within these complete training recipes.

\input{sections/grouping_results}

\subsection{Attribute Control}
\label{sec:dimension-specific-control}
\label{sec:qualitative-example}

We examine how responses change as the target level of one style attribute
varies, and whether other response attributes change with it.
For a fixed question, we compare five profiles that hold three attribute
levels fixed and vary the fourth from 1 to 5. Each profile uses its own
learned parameters. A judge that does not see the targets rates all
four response attributes. \emph{Tracking} measures how closely an
attribute follows its target level; \emph{coupling} measures changes
in the other attributes. We compute these using repeated-measures
correlations \citep{bakdash2017repeated} on scorable responses to five
questions and four backgrounds per attribute, across three seeds.

\begin{figure}[!t]
  \centering
  \includegraphics[width=0.94\linewidth]{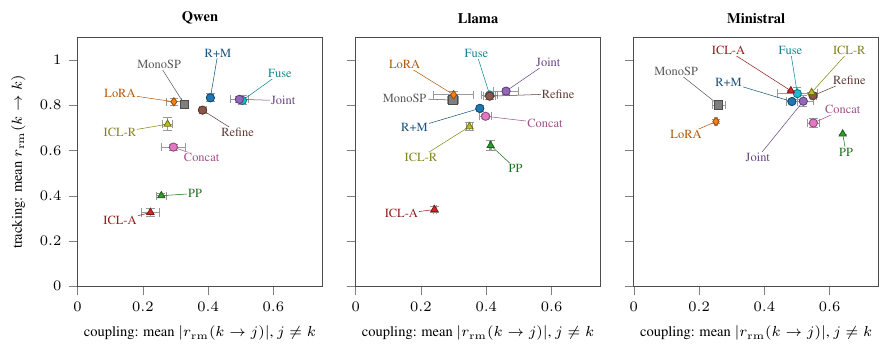}
  \caption{Attribute tracking comes with cross-attribute coupling.
  Tracking averages target correlations; coupling averages absolute
  non-target correlations. Error bars show sample SD across three seeds.
  R+M = \refinemix{};
  PP = ProfilePrompt; LoRA = PP+LoRA-r16; ICL-A/R = ICL-All/RAG.
  Full signed matrices appear in \cref{fig:control-heatmaps-all}.}
  \label{fig:attribute-control}
\end{figure}

\paragraph{Responses follow target levels.}
Qwen and Llama \fuse{} track target levels similarly to PP+LoRA-r16,
but respond more strongly: target slopes are 0.51--0.61 intensity points
per level, compared with 0.37--0.43 for LoRA. Ministral \refinemix{}
improves both tracking (0.82 versus 0.73) and slope (0.45 versus 0.36).

\paragraph{Other attributes also change.}
These variants have higher coupling than PP+LoRA-r16
(0.41--0.51 versus 0.25--0.30 across backbones;
\cref{fig:attribute-control}), and \textsc{MonoSP} also has lower coupling.
Their stronger response to a target therefore comes with changes in
other attributes. Adjacent target levels separate unevenly, especially
at the extremes (\cref{fig:dose-response}). Full matrices, level-by-level
analyses, and response examples appear in
\cref{app:control-correlation,app:qualitative-examples}.

\subsection{Evaluator Validation}
\label{sec:evaluator-validation}

\paragraph{External judges preserve the main comparisons.}
We re-evaluate a frozen sample of 5,202 records covering 17 methods,
three backbones, and three seeds using GPT-4o (2024-08-06),
Gemini 2.5 Pro, and Qwen3-235B-A22B, without revealing method or
backbone labels. Under the same rubric, their averaged
ratings yield method-rank correlations of 0.965--0.982 with the primary
judge. All 15 prespecified mean method differences remain positive,
including in a sensitivity check excluding Qwen3. These results
support the aggregate comparisons on the sampled conditions;
\cref{app:cross-judge-protocol} reports individual confidence intervals,
missing ratings, and the sensitivity analysis.
Prefix and LoRA methods draw on the same teacher-generated corpus,
controlling the data source in that comparison; comparisons with
prompting may still favor styles learned from the teacher.

\paragraph{The metric measures requested style.}
Checks on existing human-annotated datasets support sensitivity to
verbosity, formality, creativity, and related aspects of warmth
(\cref{app:judge-validity}). These assess attribute sensitivity; generated
outputs in our experiments are evaluated by model judges.
Frequent ties between neighboring target levels limit fine-grained
calibration. We therefore use the score to assess aggregate style
alignment and separately test practical value through user behavior
in deployment.

\subsection{Online Personalization in Production}
\label{sec:online-ab}

We apply \method{} to personalized push-message generation and evaluate
real-user responses in a randomized production A/B test.
Both arms use Qwen3.5-35B-A3B and the same delivery-frequency cap.
The baseline provides explicit style instructions. The treatment uses
\refinemix{} without those instructions for eligible profiles, covering
64.64\% of users, and follows the baseline route otherwise.
Metrics include the entire bucket, including these fallback users.

We select \refinemix{} to balance style alignment, attribute control,
and generation stability. On the offline Qwen2.5 backbone, from the same
model family as the deployed model, it outperforms all tested LoRA,
prompting, and retrieval baselines, as well as \textsc{MonoSP}: its
Full-625 score is 6.47, versus 6.09 for the strongest LoRA baseline.
It matches \joint{}'s attribute tracking (0.83), with lower coupling
than \fuse{} and \joint{} (0.41 versus 0.51 and 0.50;
\cref{tab:control-correlation}). It is also the only family member
whose rule-detected collapse rate stays at or below 0.21\% on all three
offline backbones (\cref{tab:main-results}).

Personalization raises impression-based click-through rate from
1.3390\% to 1.4259\%, a 6.49\% relative increase
(\cref{tab:online-ab}). Recipient-level click-through rate also increases
by 6.97\%. Both gains are statistically significant in the platform's
nominal two-sided tests (\cref{tab:online-ab}). Its stratified analysis
also supports a positive effect on impression-based CTR: the risk ratio
is 1.0610 (95\% CI $[1.0196,1.1041]$; nominal $p\approx0.0036$).
This positive behavioral feedback supports the practical
value of personalizing generated messages. The results describe the
deployed routing policy, including fallback. \Cref{app:online-daily}
gives the evaluation protocol and statistical analysis.

\Needspace{12\baselineskip}
\begin{table}[!htbp]
 \centering
 \caption{Personalization increases click-through rates in the randomized
 A/B test. Both metrics cover the entire bucket. Impression CTR
 counts dispatches; recipient CTR deduplicates recipients.
 Nominal two-sided $p$-values are based on platform-reported tests.
 Aggregate dashboard statistics and inference details appear in
 \cref{tab:online-ab-full}.}
 \label{tab:online-ab}
 \small
 \begin{tabular*}{\linewidth}{@{\extracolsep{\fill}}lrrrr@{}}
  \toprule
  Metric & Baseline & \refinemix{} policy & Relative change & Nominal $p$ \\
  \midrule
  Impression CTR & 1.3390\% & 1.4259\% & $+6.49\%$ & $1.03\times10^{-5}$ \\
  Recipient CTR & 2.3804\% & 2.5463\% & $+6.97\%$ & $6.18\times10^{-6}$ \\
  \bottomrule
 \end{tabular*}
\end{table}

%% file: sections/grouping_results.tex
\subsection{Training Data and Prompt Segmentation}
\label{sec:design-value}
\label{sec:grouping-controls}

\paragraph{Decoupled training and reusable initialization.}
We examine whether the first stage can retain competitive alignment
while providing the engineering benefits of independent block training
and reuse. Each block is learned with the other blocks held at their
neutral initialization, so its training does not depend on already
learned blocks. The saved blocks provide a reusable initialization for
multiple Stage 2 variants.

\paragraph{Data shuffling and prompt segmentation.}
We compare two choices on 64 common profiles and 17 questions, with one
training and partition seed. For the data, we either keep preference
pairs grouped by attribute or shuffle the same pairs across attributes
into four balanced subsets. For the prompt, segmented training learns
one block independently on each subset; unsegmented training updates
all 256 prompt vectors on every batch. In the unsegmented case, updates
continue on the same prompt as training moves between subsets.
Within each Stage 2 branch, the controls match pair exposure,
learning-rate schedules, and reference-reset rules.
\Cref{tab:grouping-controls} compares the resulting adapted
prompts using the mean of the four attribute-fit scores and equal profile
weights. Its metric and weighting differ from the main table;
\cref{app:grouping-study} gives the protocol and missing-rating handling.

\input{sections/grouping_main_table}

\paragraph{Observed alignment across training organizations.}
In the adaptation branches shown in \cref{tab:grouping-controls},
segmented and unsegmented training yield close observed means under
both data organizations. These results support independent block
training as a practical initialization choice with the flexibility of
decoupled training and reuse. The main-table comparison with
\textsc{MonoSP} provides evidence for the complete two-stage recipes:
\fuse{} on Qwen and Llama and \refinemix{} on Ministral improve the
Full-625 mean by 0.61, 0.29, and 0.11 points, respectively
(\cref{sec:main-results}). Together, these comparisons show how a
reusable first stage can be combined with effective overall adaptation.

%% file: sections/grouping_main_table.tex
\begin{table}[!htbp]
  \centering
  \caption{Training-data and prompt-segmentation controls on 64 equally
  weighted profiles and 17 questions, seed 42. Values average the four
  attribute-fit scores. All rows use \fuse{} on Qwen/Llama and
  \refinemix{} on Ministral in Stage 2. Shuffled data redistribute the
  same pairs into balanced mixed-attribute subsets. Segmented training
  learns blocks independently; unsegmented training updates the full
  prompt. Cells with missing ratings use bound midpoints
  (\cref{app:grouping-study}).}
  \label{tab:grouping-controls}
  \small
  \setlength{\tabcolsep}{3pt}
  \begin{tabular*}{\linewidth}{@{\extracolsep{\fill}}lcccc@{}}
  \toprule
  Training data & Segmented training & Qwen & Llama & Ministral \\
  \midrule
  By attribute & Yes & 6.650 & 6.036 & 6.395 \\
  Shuffled & Yes & 6.698 & 5.945 & 6.432 \\
  By attribute & No & 6.644 & 6.051 & 6.453 \\
  Shuffled & No & 6.652 & 6.064 & 6.563 \\
  \bottomrule
  \end{tabular*}
\end{table}

%% file: sections/05_discussion.tex
\section{Limitations and Conclusion}
\label{sec:discussion}
\label{sec:conclusion}

\paragraph{Limitations.}
Offline evaluation uses 17 held-out questions and 625 style profiles.
Generalization to unseen profile combinations and broader tasks is left
to future work. Training uses a single teacher, and fine-grained level
calibration can be improved further. The grouping controls cover 64
profiles under a single seed. The online A/B test measures click
engagement, which is an indirect proxy for user satisfaction; direct user
surveys were not conducted due to cost and time constraints.

\paragraph{Conclusion.}
\method{} is a family of methods that encodes style guidance into reusable
input prefixes through attribute-level and overall-style preference
learning. Across 625 profiles and three backbones, the highlighted members
improve full-grid style fit over prompting, retrieval, and per-profile
LoRA baselines. External judges corroborate sampled comparisons, and a
randomized online deployment of a \refinemix{} policy shows higher click
engagement.

%% file: sections/07_statements.tex
\subsection*{AI Use Statement}

Generative AI assistants supported the development of the experimental
methodology and statistical analyses, interpretation of results, code implementation and debugging,
literature search, figure preparation, and manuscript drafting and
revision. In the experiments, a commercial closed-source LLM generated
training responses, ranked overall-style pairs, and provided style-fit
and intensity ratings. External Evaluator A generated controlled rewrites.
Evaluators A--C supplied blinded reference labels
and external fit ratings for evaluator validation; an earlier validation
also used Evaluator B to check content preservation. The user-weighted
analysis also uses existing LLM-inferred style labels. We distinguish
model-generated labels and ratings from the existing human judgments
used to validate the evaluator. Verification includes unit tests for
statistical routines, independent recomputation from stored evaluation
records, and checking cited papers against their original sources.
The authors directed the work and take responsibility for the final
text, analyses, and claims, including AI-assisted contributions.

\subsection*{Ethics Statement}

The user-profile data come from a deployed commercial assistant and were processed to
protect user privacy. Use of these data and the product A/B test followed
company privacy requirements and remained within the scope of user
authorization. The user-weighted evaluation uses
aggregate counts of inferred style profiles; the paper does not disclose
identifying user records. Training examples are synthetic responses to
generic questions under predefined style profiles. Evaluator validation
reuses existing human annotations and does not involve a newly recruited
participant study. Separately, the ongoing randomized product A/B test
involves live delivery of generated push messages; we report aggregate
exposure and click statistics from an interim analysis. Only users
with an eligible style and sufficient profile confidence receive the
adapted route; others retain the baseline. No identifying query history
or individual click log is disclosed. Click engagement is distinguished
from direct satisfaction, and we do not infer long-term benefit from
this interim result. Inferred profiles and automated scores may reflect
model biases and should not be equated with users' stated preferences
or satisfaction. Style adaptation may also make unsupported answers more
convincing; improved style fit does not establish factual reliability
or safety, which require separate evaluation.

\subsection*{Reproducibility Statement}

\Cref{sec:method} specifies the training objectives and inference
procedure. \Cref{app:data,app:implementation} describe profile
construction, preference-pair generation and filtering, test questions,
model configurations, training budgets, and checkpoint selection.
\Cref{app:evaluation,app:failure-audit,app:attribute-control} document
scoring, aggregation, failure handling, and the control analyses.
We retain generated responses and ratings for offline analysis, and
independently recompute the reported control correlations and LoRA
budget comparisons from the stored records. The main comparisons report
variation across three seeds; the longer LoRA schedule check is explicitly
limited to seed 42. The training-data and prompt-segmentation controls also use
seed 42; \cref{app:grouping-study} specifies their schedules, scoring,
and missing-rating handling. The appendix supplies the full fit rubric, parser
behavior, explicit generation settings, and collapse rules with archived
review-label counts. Historical checkpoint generation configurations
were not captured in the retained manifests, limiting exact regeneration.
Cross-judge and target-matching tables are derived from stored results;
no main-table scores were replaced. Online statistics are reported from
the experiment dashboard, with aggregate rates and pooled and stratified
analyses in \cref{app:online-daily}. Stratum-level exposure and click counts
and user-level logs are not included, so the tests and stratified interval
cannot be independently recomputed from these summaries. Exact regeneration also depends on the
availability and versioning of external model APIs.
Teacher and evaluator model names are omitted in this manuscript;
their roles and inference settings are reported using consistent identifiers.

%% file: sections/appendix.tex
\paragraph{Guide to the supplementary evidence.}
\Cref{app:data,app:implementation} specify data, training, and deployment
state; \cref{app:grouping-study} specifies the training-data and
prompt-segmentation controls. \Cref{app:evaluation} gives the scoring
prompt, judge validation, and aggregation.
\Cref{app:failure-audit} explains generation failures;
\cref{app:control-correlation} documents the
attribute-control analysis used in the main text. \Cref{app:online-daily}
reports the online A/B statistics.

\section{Preference Data and Style Profiles}
\label{app:data}

\subsection{Style Attributes and Profile Definition}
\label{app:profile-mapping}

The four attributes describe practical choices in response style.
Deployed style presets motivate their relevance
\citep{openai2025gpt51,openai2026personality,openai2026characteristics};
human-annotated corpora provide the precedents below.
\begin{center}
\small
\begin{tabular}{@{}p{0.14\linewidth}p{0.22\linewidth}p{0.25\linewidth}p{0.30\linewidth}@{}}
\toprule
Attribute & Level 1 & Level 5 & Human-annotation precedent \\
\midrule
Formality & Casual, conversational & Formal, professional or academic & Register across genres \citep{pavlick2016empirical} \\
Concision & Elaborate, with examples & Brief and direct & Verbosity in HelpSteer2 \citep{wang2024helpsteer2} \\
Warmth & Detached, factual & Caring and encouraging & Empathy in support \citep{sharma2020computational} \\
Creativity & Plain, literal & Original perspectives and imagery & Creativity in OpenAssistant \citep{kopf2023openassistant} \\
\bottomrule
\end{tabular}
\end{center}
Profiles use five ordered levels in this fixed attribute order, yielding
$5^4=625$ combinations. Level 3 anchors neutral professional language,
moderate elaboration, friendliness, and moderately vivid expression;
\cref{app:scoring-rubric} gives every level anchor. Higher levels specify
more of an attribute, not higher quality. The levels are an operational
discretization, not psychometrically equal intervals. Attributes can
interact in text, motivating the target and non-target analyses;
warmth extends beyond supportive empathy, and creativity concerns
expression rather than factual invention.

\subsection{Preference Pair Generation and Cleaning}
\label{app:preference-data}

\paragraph{Single-attribute data.}
Generation uses the primary commercial closed-source LLM at temperature 0.7.
The teacher receives the training question and a four-coordinate style profile
whose non-target coordinates are all 3. One response is generated at the
target profile's level on the selected coordinate and another at its contrasting
extreme. Targets 1--2 contrast with 5 and targets 4--5 with 1. For target 3,
the SHA-1 hash of the profile index, question index, and attribute selects
the rejected extreme deterministically. In the final 10,000 neutral-target
pairs, 4,961 compare against 1 and 5,039 against 5. The completed dataset
contains 50,000 pairs, exactly 20 per profile and attribute, with distinct
preferred and rejected strings. No ranking judge selects these labels;
the intended generation conditions define the contrast.

\paragraph{Overall style comparisons.}
Farthest-point sampling starts at the target profile, selects the grid
point with largest squared Euclidean distance, then selects the point
maximizing its minimum distance to the selected set. The teacher generates
one response under each of the three style profiles. Candidates are ranked
by their fit to the target style, first using the final fit score and then
the sum of four attribute scores. A tied final score is usable
only if the attribute-score-sum gap is at least 8. Fewer than two scored
candidates, an insufficient gap, or identical selected strings make a
pair unusable and prevent it from being retained.

The completed raw corpus contains 12,500 pairs. A consistency filter
requires the preferred candidate to be generated under the requested style profile.
This removes 22 pairs whose preferred response came from a distant profile. The resulting 12,478
pairs cover all 625 profiles: 614 profiles have 20 pairs and 11 have 15--19.
Of retained pairs, 12,392 have a positive final-score gap; 86 have tied
final scores but attribute-score-sum gaps of 10--25. This construction
provides synthetic style-preference supervision. The consistency filter
does not certify factual equivalence or human preference, and teacher
generation and fit scoring use the same model family.

\paragraph{Shared data sources.}
The mixed corpus pools 50,000 attribute pairs and 12,478 overall-style
pairs, with each record included once before shuffling.
A typical profile has 80 attribute pairs and 20 overall-style pairs (4:1).
In Stage 2, \fuse{} uses only overall-style pairs, while \refinemix{}
uses the 62,478-pair mixed corpus, as do \textsc{MonoSP} and the matched
LoRA controls. These shared
sources do not imply matched optimizer steps or wall-clock budgets.

\subsection{Training and Test Questions}
\label{app:questions}

The evaluation unit is a profile--question combination. The same 17
questions are crossed with all 625 requested profiles, giving 10,625
records per method, backbone, and seed. The questions span eight
everyday topic/scenario categories (\cref{tab:question-composition}),
including communication, motivation, learning, technology, and decisions.
They are open-ended explanatory questions that permit multiple response
styles. The 20 training questions use distinct text and identifiers;
test categories also occur in training, so this split tests new questions
within the covered scenarios rather than held-out-domain transfer.

\begin{table}[!htbp]
  \centering
  \caption{Composition of the actual training and evaluation question sets.
  Each test question is evaluated under all 625 profiles.}
  \label{tab:question-composition}
  \small
  \begin{tabular}{@{}lrr@{}}
    \toprule
    Scenario category & Training questions & Test questions \\
    \midrule
    Daily life & 2 & 3 \\
    Social interaction & 2 & 2 \\
    Personal development & 2 & 2 \\
    Workplace & 2 & 2 \\
    Learning & 2 & 2 \\
    Technology in everyday life & 2 & 2 \\
    Values and meaning & 2 & 2 \\
    Decision-making & 2 & 2 \\
    Emotion & 2 & 0 \\
    Behavior & 2 & 0 \\
    \midrule
    Total & 20 & 17 \\
    \bottomrule
  \end{tabular}
\end{table}

\section{Implementation and Optimization Details}
\label{app:implementation}

\begin{table}[!htbp]
 \centering
 \caption{Five tested \method{} family members and two training controls.
 The members vary updated parameters and Stage 2 data after attribute
 learning; the controls stop after Stage 1 or skip it. Every configuration
 yields one 256-vector prefix. Bold names mark the two highlighted members.}
 \label{tab:training-variants}
 \small
 \begin{tabular*}{\linewidth}{@{\extracolsep{\fill}}llll@{}}
 \toprule
 Variant & Initialization & Updated parameters & Training data \\
 \midrule
 \textbf{\fuse{}} & Attribute-trained blocks & $W_p,b_p$ & Overall style \\
 \textsc{Refine} & Attribute-trained blocks & $E_p^{\mathrm{concat}}$ & Overall style \\
 \textbf{\refinemix{}} & Attribute-trained blocks & $E_p^{\mathrm{concat}}$ & Mixed \\
 \joint{} & Attribute-trained blocks & $E_p^{\mathrm{concat}},W_p,b_p$ & Overall style \\
 \textsc{Joint+Mix} & Attribute-trained blocks & $E_p^{\mathrm{concat}},W_p,b_p$ & Mixed \\
 \midrule
 \textsc{Concat} & Attribute-trained blocks & None & --- \\
 \textsc{MonoSP} & Neutral $E^0$ & $E_p$ & Mixed \\
 \bottomrule
 \end{tabular*}
\end{table}

\subsection{Backbone Configurations and Prompt Injection}
\label{app:backbone-configurations}

The prefix contains 256 vectors with the backbone's embedding dimension.
It replaces a fixed span at the start of the system-message body,
preserving the chat delimiters and remaining fixed system text:
\begin{center}
\begin{minipage}{\linewidth}
\centering
\small
\texttt{[system delimiter]} $E_p$ (256 vectors)
\texttt{[remaining fixed text] [end system]}\\
\texttt{[user delimiter]} $x$ \texttt{[end user] [assistant delimiter]}.
\end{minipage}
\end{center}

We initialize $E^0$ from token embeddings of a neutral style description
that sets all four attributes to level 3.
Every profile starts from the same initialization.
The four attribute blocks each contain 64 vectors; their training and
reference conditions are specified in \cref{app:training-details}.

\subsection{Training Hyperparameters and Checkpoint Selection}
\label{app:training-details}

Stage 1 trains four blocks per profile ($625\times4$ instances per
backbone and seed), each on 20 attribute pairs. Profiles sharing an
attribute level have independent response samples and profile-dependent
neutral-target contrasts. Blocks are reused across Stage 2 variants
within a profile; cross-profile sharing and unseen combinations are not
evaluated.

All soft-prompt strategies use 256 prefix vectors. Attribute initialization
trains four 64-vector blocks independently, with a neutral-system-text
initialization $E^0$ and fixed reference $E^0$. Direct \textsc{MonoSP}
training also uses reference $E^0$; Stage 2 adaptation fixes its
reference to a frozen copy of the initial concatenated attribute prefix $E_p^{\mathrm{concat}}$. The DPO coefficient
is $\beta=0.1$ throughout.

Within each training stage, we retain the checkpoint maximizing an
exponential moving average of $(r^+-r^-)+0.5r^+$, where
$r^\pm=\beta\log[\pi(y^\pm\mid x,E_p)/\pi(y^\pm\mid x,E_p^{\mathrm{ref}})]$ are batch-averaged DPO implicit rewards.
For Stage 1, substitute $\widetilde E_{p,k}$ for $E_p$ and $E^0$ for $E_p^{\mathrm{ref}}$.
The moving average assigns weight 0.3 to the current statistic and 0.7
to its preceding value. Attribute-block checkpoints are selected
independently. Selection uses training statistics only, without held-out
judge scores.
LoRA uses the same statistic and smoothing coefficient, logs every
optimizer step, and restores the selected adapter before saving; it is
not evaluated using the final training state by default.

\subsection{Baseline Configurations and Training Budgets}
\label{app:baseline-details}

During Stage 2 adaptation, \textsc{Refine} and \refinemix{} optimize
$md$ parameters, \fuse{} optimizes $d^2+d$, and \joint{} and
\textsc{Joint+Mix} optimize their sum. \textsc{MonoSP} directly optimizes
$md$ parameters; \textsc{Concat} makes no updates after attribute
initialization. All strategies can be represented by an effective
$m\times d$ prefix at inference. These counts describe trainable parameters, not matched
computational budgets: optimization schedules and wall-clock costs can
differ. The affine transformation is independent of the query and is
eligible for precomputation. Inference requires neither a reference-policy
pass nor DPO updates.

\subsubsection{Matched Preference Data and Training Budgets}
\label{app:lora-budget}

LoRA and \textsc{MonoSP} use the same multiset of 50,000 attribute pairs
and 12,478 overall-style pairs, verified by profile, query, chosen and
rejected responses and matching input hashes across backbones.
Each of 614 profiles has 100 pairs; 11 have 95--99.
\Cref{tab:training-budget} gives nominal budgets at effective batch size
four and DPO $\beta=0.1$. Stage 1 uses 100 epochs per attribute at
$10^{-5}$; Stage 2 uses 20 epochs at $5\times10^{-6}$.
\textsc{MonoSP} uses 100 mixed-data epochs at $10^{-5}$.
LoRA uses 20 epochs at $5\times10^{-5}$, projections $q,k,v,o$,
scaling $\alpha=2r$, and dropout 0.05. All ranks 4/8/16, with and without
profile prompting, are reported. These are the evaluated recipes;
total search trials and comparable measured GPU costs are unavailable.

\begin{table}[!htbp]
 \centering
 \caption{Nominal training budget per profile with 80 attribute pairs and
 20 pairs comparing overall style. Pair presentations count repeated use across
 epochs. Shared Stage 1 is counted once for each staged method's training
 path; these are recipe-derived counts, not measured GPU costs.}
 \label{tab:training-budget}
 \small
 \begin{tabular*}{\linewidth}{@{\extracolsep{\fill}}lrrr@{}}
 \toprule
 Training path & Stage 1 steps & Later steps & Pair presentations \\
 \midrule
 \fuse{} / \joint{} / \textsc{Refine} & 2,000 & 100 & 8,400 \\
 \refinemix{} / \textsc{Joint+Mix} & 2,000 & 500 & 10,000 \\
 \textsc{MonoSP} & 0 & 2,500 & 10,000 \\
 LoRA (each rank and prompt condition) & 0 & 500 & 2,000 \\
 \bottomrule
 \end{tabular*}
\end{table}

For complete profiles, \refinemix{} and \textsc{MonoSP} both use 2,500
steps and 10,000 pair presentations. The former presents attribute and
overall-style pairs 120 and 20 times, respectively; the latter presents
every pair 100 times. Schedules and reference policies differ, and the
11 incomplete profiles have different totals; equal nominal counts do
not imply equal measured compute.

\paragraph{Longer LoRA training schedules.}
\label{app:lora-longer-schedule}
We train PP+LoRA-r4/r16 from initialization for 100 epochs on the 64
Top-64 profiles, 17 questions, and seed 42. Each profile has 100 pairs;
20/50/84/100 epochs correspond to 2,000/5,000/8,400/10,000 presentations.
Data, initialization seed, and peak learning rate are fixed; 10\% warmup
and linear decay are stretched across the longer schedule. We evaluate
the best training-EMA checkpoint available at each budget and the final
100-epoch weights, comparing with the original 20-epoch run and its own
schedule. Paired profile-cluster intervals use 10,000 draws and the
same collapse-zero and missing-score rules as the main results.

\Cref{tab:lora-budget-gains} shows modest Qwen gains and declines on
Llama and Ministral; final weights do not reverse the pattern.
Even the best longer-schedule checkpoint across ranks remains at least
0.44 below Qwen \fuse{} with equal-profile weights and 0.72 below with
Top-64 weights. This supports the 20-epoch baseline as a practical budget,
without establishing convergence: Qwen-r16's upper interval bound 0.161
exceeds the prespecified 0.15-point material-gain threshold.
The main comparison retains the original three-seed, 20-epoch results.

\begin{table}[!htbp]
 \centering
 \caption{Change in style-fit score from the original 20-epoch model to
 the best training-EMA checkpoint within 100 epochs. Estimates and
 95\% paired profile-cluster bootstrap intervals use seed 42;
 Top-64 weights match the main paper.}
 \label{tab:lora-budget-gains}
 \small
 \begin{tabular*}{\linewidth}{@{\extracolsep{\fill}}lrcc@{}}
 \toprule
 Backbone & Rank & Equal-profile gain [95\% CI] & Top-64 gain [95\% CI] \\
 \midrule
Qwen & 4 & $+0.063\;[-0.001, +0.125]$ & $+0.096\;[-0.004, +0.203]$ \\
Qwen & 16 & $+0.088\;[+0.012, +0.161]$ & $+0.050\;[-0.098, +0.207]$ \\
Llama & 4 & $-0.250\;[-0.360, -0.148]$ & $-0.306\;[-0.460, -0.155]$ \\
Llama & 16 & $-0.222\;[-0.354, -0.099]$ & $-0.224\;[-0.470, +0.008]$ \\
Ministral & 4 & $-0.076\;[-0.125, -0.028]$ & $-0.083\;[-0.157, -0.001]$ \\
Ministral & 16 & $-0.146\;[-0.236, -0.070]$ & $-0.318\;[-0.696, -0.015]$ \\
 \bottomrule
 \end{tabular*}
\end{table}

\subsubsection{Profile State and Inference Cost}
\label{app:deployment-state}

A query-independent effective prefix
$E_p=E_p^{\mathrm{concat}}W_p^\top+\mathbf1b_p^\top$ contains $256d$
values and can be materialized once per profile. The current loader
instead retains blocks and affine weights ($256d+d^2+d$ values), including
an identity transform for \refinemix{}. Thus exported prefix size and
saved checkpoint size differ (\cref{tab:deployment-state}).

LoRA on language-model $q,k,v,o$ contains $Lr(6d+2d_{\mathrm{KV}})$
values, with no trained biases. The $(d,L,d_{\mathrm{KV}})$ tuples are
$(3584,28,512)$, $(4096,32,1024)$ and $(4096,34,1024)$ for Qwen,
Llama and Ministral.\footnote{Architecture sources:
\href{https://huggingface.co/Qwen/Qwen2.5-7B-Instruct/raw/main/config.json}{Qwen configuration},
\href{https://github.com/meta-llama/llama-models/blob/main/models/sku_list.py}{Meta model specifications}, and
\href{https://huggingface.co/mistralai/Ministral-3-8B-Instruct-2512-BF16/raw/main/config.json}{Ministral configuration}.}
Counts exclude any vision-side tensors. Parameters are saved in FP32;
BF16 prefix sizes give the backbone-precision payload.

\begin{table}[!htbp]
 \centering
 \caption{Calculated tensor payload per profile, in MiB ($2^{20}$ bytes).
 The first two rows describe an exported effective prefix; the following
 rows count FP32 parameter tensors (LoRA: language-model projections).
 File headers, metadata,
 optimizer state, and the shared backbone are excluded. The final row
 separately gives the BF16 KV-cache payload for 256 prefix positions per
 active request, without cache sharing; it is not persistent profile state.}
 \label{tab:deployment-state}
 \small
 \begin{tabular*}{\linewidth}{@{\extracolsep{\fill}}lrrr@{}}
 \toprule
 Representation & Qwen & Llama & Ministral \\
 \midrule
 Effective prefix, FP32 & 3.50 & 4.00 & 4.00 \\
 Effective prefix, BF16 & 1.75 & 2.00 & 2.00 \\
 Stage-2 checkpoint $(E_p^{\mathrm{concat}},W_p,b_p)$, FP32 & 52.51 & 68.02 & 68.02 \\
 LoRA rank 4, FP32 & 9.63 & 13.00 & 13.81 \\
 LoRA rank 8, FP32 & 19.25 & 26.00 & 27.63 \\
 LoRA rank 16, FP32 & 38.50 & 52.00 & 55.25 \\
 \midrule
 Prefix KV cache per request, BF16 & 14.00 & 32.00 & 34.00 \\
 \bottomrule
 \end{tabular*}
\end{table}

At equal precision, rank-16 LoRA has 11.0/13.0/13.8 times the effective
prefix's values on Qwen/Llama/Ministral. The prefix occupies 256 context
positions, replacing a designated system-text span, with BF16 KV-cache
payload $2Lm d_{\mathrm{KV}}$ values per request. Unmerged LoRA adds
projection updates without prefix positions; merging moves updates into
backbone weights. These payload calculations do not establish latency
or total-memory gains. Both approaches require no reference pass or
online DPO. Users with identical profiles may share prefixes or adapters;
the unit of comparison is a distinct profile. Learned embeddings omit
target-specific plaintext instructions but imply no privacy guarantee.

\subsection{Random Seeds and Generation Settings}
\label{app:reproducibility-details}

Pipeline seeds 42/43/44 generate per-stage, per-profile child seeds
through SHA-256, initializing Python, NumPy and PyTorch CPU/CUDA RNGs.
Prefix variants share generation tags; question order and batch layout
are fixed, with ICL batches of four. Exact regeneration also depends on
hardware, libraries and model/tokenizer revisions.
\Cref{tab:generation-settings} lists explicit decoding settings.
Sampling, temperature, top-$p$ and top-$k$ are inherited from each
backbone. Their resolved historical configurations were not captured
in the retained manifests, so current defaults cannot reconstruct them.

\begin{table}[!htbp]
 \centering
 \caption{Explicit offline generation settings shared across Qwen, Llama,
 and Ministral. ``Inherited'' means not overridden by the generation call.}
 \label{tab:generation-settings}
 \small
 \begin{tabular}{@{}p{0.32\linewidth}p{0.63\linewidth}@{}}
 \toprule
 Setting & Value or handling \\
 \midrule
 Maximum new tokens & 1,024 in all Full-625 recipes \\
 Repetition penalty & 1.1 for all methods \\
 Minimum new tokens & 8 for prefix methods and Base; inherited for PP, ICL, and LoRA \\
 Sampling and temperature & Inherited separately from each loaded backbone \\
 Nucleus / top-$k$ sampling & Inherited separately from each loaded backbone \\
 End-of-sequence tokens & Full stop-token set from the backbone configuration \\
 Chat formatting & Model chat template; assistant generation prompt enabled;
 thinking disabled where supported \\
 Input truncation & 2,048 tokens for prefix/Base, PP, and LoRA;
 no truncation of ICL demonstrations \\
 Padding and output & Left padding; special tokens removed from decoded answers \\
 \bottomrule
 \end{tabular}
\end{table}

The main style-fit judge is the same commercial closed-source LLM, with temperature
0.1 and an output budget of 128 tokens. The target-hidden decimal
intensity study instead uses temperature 0 and an output budget of
256 tokens. External-judge and rewrite-generation settings are given
in \cref{app:cross-judge-protocol,app:target-match-protocol}.

\input{sections/grouping_appendix}

\section{Evaluation Protocol and Judge Validation}
\label{app:evaluation}

\subsection{Scoring Rubric and Response Parsing}
\label{app:scoring-rubric}

The following prompt is reproduced in full; placeholders specify the
question, answer, and target levels in the fixed attribute order.
The parser reads the first integer after each attribute and
\texttt{FINAL}, allowing angle brackets and rejecting echoed ranges.
Attributes are clamped to $[0,10]$ and an explicit final score to
$[1,10]$. If \texttt{FINAL} is absent, Python's rounded mean of available
attributes is used and clamped to $[1,10]$; no parseable score is a
scoring failure. An explicit final score is retained without recomputing
sentence limits. Collapse receives zero later
(\cref{app:collapse-detection}); API and parsing failures remain missing.
Validation uses the stricter parser in \cref{app:cross-judge-protocol}.

\input{sections/evaluator_rubric}

\subsection{Judge Validity and Scoring Variability}
\label{app:judge-validity}

\paragraph{Construct checks with human annotations.}
The validation suite evaluates the shared target-conditioned scoring
function on HelpSteer2 verbosity \citep{wang2024helpsteer2}, PT16 formality
\citep{pavlick2016empirical}, OpenAssistant creativity
\citep{kopf2023openassistant}, politeness
\citep{danescu2013politeness}, and EPITOME empathy
\citep{sharma2020computational}. These are existing human annotations,
not newly collected satisfaction ratings for our methods. The same text
is scored under high and low targets. For HelpSteer2 same-question pairs
with human verbosity-label gaps of at least two, the higher-concision
target should prefer the less verbose answer and the lower-concision
target the more verbose answer. Of 240/238 complete high/low-target
pairs, 57/26 receive tied fit scores. Agreement is $182/183=99.45\%$
and $182/212=85.85\%$ excluding ties; counting ties as non-success gives
$182/240=75.83\%$ and $182/238=76.47\%$. These results use human
verbosity labels directly. On OpenAssistant,
creativity-fit scores correlate 0.399 with human creativity and 0.104
with human quality labels (Spearman), supporting attribute sensitivity.
Human anchors also reveal limited separation: the high-creativity curve
is not strictly monotone, and moderate versus strong empathy is only
weakly distinguished. Politeness and empathy cover related aspects of
warmth rather than the identical construct.

\input{sections/evaluator_supplement}

\paragraph{Repeated scoring and input sensitivity.}
On 100 fixed inputs scored five times each, the mean within-input sample
SD of the final 0--10 score is 0.123; 79 inputs have identical scores
on all five repeats. The 90th-percentile SD is 0.447. Rewording the
question and reversing profile-field order yield mean absolute deviations
of 0.246 and 0.394 from the repeated-score mean, respectively. We keep
the presentation format fixed across methods. These checks quantify
within-judge repeatability and input sensitivity, not independence of
main-table records or human agreement. They are separate from the
target-hidden decimal-intensity repeats in \cref{app:control-correlation}.

\paragraph{Connection to human choices.}
On public Arena pairs with explicit style requests
\citep{zheng2023judging}, the fit scorer predicts the human winner in
59.9\% of 302 comparisons with non-tied fit scores. At score gaps of
at least five, agreement is 82.9\% on 41 pairs. A generic quality judge
achieves 70.2\% on the same 302 comparisons, so style fit is an informative
but incomplete component of overall preference. The decided sample has
220 concision, 66 creativity, and only eight pairs each for formality
and warmth. A complementary HelpSteer2 subset with length requests gives
67.8\% directional agreement between fit and human helpfulness differences
on 379 pairs. These checks concern associations between style fit and
overall preference in existing datasets. The randomized deployment in
\cref{sec:online-ab} supplies separate evidence from real-user clicks on
our system's outputs.

\subsection{Profile Weighting and Statistical Procedures}
\label{app:statistical-procedures}

Full-625 crosses 625 profiles with 17 held-out questions, giving 10,625
records per method and seed. Top-64 selects the 64 most frequent of 226
observed profile types before confidence filtering. Excluding 1,039
low-confidence users leaves 13,178 medium/high users; the selected
profiles cover 12,488 (94.76\%). Answers are unchanged: each method and
seed still contributes $64\times17=1,088$ Top-64 records. The analysis
reweights trained profiles rather than testing unseen ones.

\paragraph{Aggregation and uncertainty.}
For a given backbone and method, let $V_{sp}$ be the set of questions for
style profile $S_p$ and seed $s$ with either a valid judge score or an assigned zero
for collapse. Let $z_{spq}$ denote the resulting score. We report the
unweighted Full-625 record mean $U_s$ and the confidence-filtered,
frequency-weighted Top-64 mean $W_s$:
\begin{equation}
 U_s=\frac{\sum_{p\in\mathcal P_{625}}\sum_{q\in V_{sp}}z_{spq}}
                 {\sum_{p\in\mathcal P_{625}}|V_{sp}|},
 \qquad
 W_s=\sum_{p\in\mathcal P_{64}}\frac{n_p}{12{,}488}
       \frac{\sum_{q\in V_{sp}}z_{spq}}{|V_{sp}|}.
 \label{eq:aggregation}
\end{equation}
Here $\mathcal P_{625}$ and $\mathcal P_{64}$ index the two profile sets,
and $n_p$ counts retained users with profile $S_p$. Confidence determines
inclusion, not a probability weight. Full-625 averages valid/zero records;
Top-64 first averages questions within each profile, then weights users.
For example, $(2,4,3,2)$ has weight $1,679/12,488=13.44\%$, versus
$1/64=1.56\%$ under equal-profile weighting. Every selected profile has
valid records.
We report the mean and sample SD across seeds 42/43/44; relative gains
divide the unrounded mean difference by the baseline mean.
Seed variation includes training, generation and judging. Some variants
share Stage 1 checkpoints; Base reuses 17 answers across profiles, whose
mapping is inferred from grid IDs and remains provisional. Individual
records are therefore not independent replications. The grouping study
uses the separate denominator and bounds in \cref{app:grouping-study}.

\section{Generation Failure Audit}
\label{app:failure-audit}

\subsection{Generation Collapse Across Seeds and Backbones}
\label{sec:collapse-seeds}

Collapse receives zero in the style-fit means. The counts below use all
10,625 Full-625 records per method and seed; they show rare detected
Llama failures and persistent Ministral failures. Qwen \joint{} and
\fuse{} have no flagged outputs and outperform prompting, retrieval and
LoRA in every seed on both Full-625 and Top-64.
\begin{center}
\small
\begin{tabular}{llrrr}
\toprule
Backbone & Method & Seed 42 & Seed 43 & Seed 44 \\
\midrule
Qwen & \joint{} & 0 & 0 & 0 \\
Qwen & \fuse{} & 0 & 0 & 0 \\
Llama & \joint{} & 5 & 9 & 5 \\
Llama & \fuse{} & 16 & 8 & 14 \\
Ministral & \joint{} & 2,094 & 1,946 & 2,001 \\
Ministral & \fuse{} & 2,477 & 2,435 & 2,449 \\
\bottomrule
\end{tabular}
\end{center}

\paragraph{Llama's frequent-profile failure.}
Profile $(2,4,3,3)$ represents 879 users, or 7.04\% of Top-64 weight
versus 0.16\% of the grid. Its \joint{} scores are 5.688/1.647/1.294
and \fuse{} scores 5.706/1.412/1.647 in seeds 42/43/44. In seeds 43/44,
answers contain style meta-instructions, prompt recitations or fragments;
the judge assigns 1--2 while the detector flags at most 3/17 answers.
This profile accounts for more than the entire seed-43 Top-64 decline
and 93\% of the seed-44 decline for \joint{} (92\%/73\% for \fuse{}).
The corresponding Top-64 means are 5.969/5.739/5.636 and
6.113/5.785/5.719. Seed-42 \fuse{} and \joint{} exceed \textsc{MonoSP}
(5.845) and PP+LoRA-r4 (5.747). \textsc{Refine} also deteriorates on
this profile (5.824/2.765/1.353), while \textsc{Concat}, both Mix
variants and \textsc{MonoSP} remain between 4.1 and 4.8.

On Ministral, \joint{}/\fuse{} collapse on 18.3--19.7\%/22.9--23.3\%
of grid records and 21.8--25.6\%/24.0--29.3\% of Top-64 records per
seed. \refinemix{} leads style fit in every seed with only 0.21\%
three-seed grid collapse. On $(2,4,3,3)$, \joint{}/\fuse{} loop on all
17 questions in seeds 43/44, whereas the other staged variants give
substantive responses. These patterns localize failures without
identifying their cause; three-seed means remain the primary summaries.

\subsection{Collapse Detection and Manual Review}
\label{app:collapse-detection}

The detector uses answer text, not style scores or backbone identity;
missing/non-string answers are not automatically empty. It checks:
\begin{enumerate}
\item \textbf{Empty/symbol-only:} strip Unicode format characters and
whitespace; flag empty text or text without a Unicode letter/digit.
\item \textbf{Placeholders:} case-folded word tokens contain only
repeated response/answer/user/assistant labels (optionally ``the''), or
the complete acknowledgments got it/gotcha/ok/okay/understood.
\item \textbf{Literal loops:} a 1--100-character block repeats at least
ten times over $\geq200$ characters and half the whitespace-normalized
answer. The prefilter requires $\geq200$ characters and either a zlib
UTF-8 compression ratio below 0.50 or $>40$ whitespace tokens with
distinct-token fraction below 0.25 in the first 200.
\item \textbf{Low-diversity loops:} $\geq80$ tokens, distinct fraction
below 0.25 overall and in the first or last 200 tokens, plus normalized
compression ratio below 0.35. Token identity is case-sensitive.
\end{enumerate}
Compression, shortness, low scores or multilingual text alone do not
trigger zeroing; unflagged candidates retain valid scores.
Archived review contains 204 entries for 179 answer hashes: 136 collapse
and 43 keep. Collapse labels apply to identical strings; keep labels do
not override deterministic rules. Review adds 169 zero-scored records
(70 Llama, 99 Ministral, none Qwen) across the 153 cells. It is not an
exhaustive blinded review, so detected rates remain lower bounds.

\subsection{Failure Rates and Missing-Score Handling}
\label{app:failure-handling}

We use the stored, parsed final score produced by the shared rubric;
\cref{app:scoring-rubric} gives the full scoring prompt and parser.
Answers identified as collapsed by deterministic rules (e.g., empty,
placeholder, or repetitive output) or existing manual-review labels receive
zero and remain in the denominator. For the main-table comparisons,
we exclude only answers that are not
labeled as collapsed but have missing or invalid judge scores. Across the
153 backbone--method--seed combinations, 246 such records are excluded on the full grid
and nine on Top-64 (one Llama \joint{}, seven Ministral \joint{}, and one
Ministral \textsc{Joint+Mix} record). Rule-detected collapse rates (with existing review corrections) always use
all available records as the denominator.
The separate grouping controls retain the full planned denominator and
bound missing ratings as described in \cref{app:grouping-study}; the
exclusions in this subsection do not apply to that study.

\subsection{Qualitative Examples and Failure Cases}
\label{app:qualitative-examples}

\Cref{tab:qualitative-example} uses the held-out satisfaction question
from the Qwen seed-42 generation files. The profiles differ only in
concision; Base reuses its profile-independent answer. Excerpts preserve
the first two complete sentences (or the entire answer if shorter),
with list and paragraph spacing normalized. The brief \fuse{} answer
is complete; the other answers continue after the quoted opening.

Base gives the same answer to both profiles, and ProfilePrompt still
elaborates under the brief profile. \fuse{} changes from an
explanation to a single sentence. These excerpts illustrate style
changes, not overall answer quality.

\begin{table}[!htbp]
  \centering
  \caption{First two sentences, or the full answer when shorter, from
  Qwen seed 42. Profiles A $(3,1,3,3)$ and B $(3,5,3,3)$ differ only in
  requested concision. Profile order is formality, concision, warmth,
  creativity. Excerpts are selected illustrations; full responses and
  source records are described in \cref{app:qualitative-examples}.}
  \label{tab:qualitative-example}
  \footnotesize
  \renewcommand{\arraystretch}{1.12}
  \begin{tabular}{@{}p{0.16\linewidth}p{0.80\linewidth}@{}}
    \toprule
    Question & Why do people feel satisfied after completing a task? \\
    \midrule
    Base (A, B) & People often feel satisfied after completing a task for several reasons:
    1. \textbf{Achievement of Goals}: Completing a task can give individuals a sense
    of accomplishment and satisfaction because it signifies that they have
    achieved something they set out to do. This achievement reinforces the
    feeling of being capable and competent. \\
    \midrule
    PP (A) & People often feel satisfied after completing a task because achieving
    goals triggers the release of dopamine in the brain, enhancing feelings
    of pleasure and accomplishment. This satisfaction reinforces positive
    behaviors and motivates individuals to tackle new challenges. \\
    PP (B) & People feel satisfied after completing a task because it signifies
    progress and achievement. This fulfillment stems from meeting goals
    and can boost self-esteem and motivation for future tasks. \\
    \midrule
    \fuse{} (A) & People often feel a sense of satisfaction after completing a task
    due to the complex interplay of psychological and physiological factors.
    When we set goals for ourselves, whether it's as simple as finishing a
    household chore or as significant as achieving a long-term career
    objective, our brain engages in a process that involves both anticipation
    and reward. \\
    \fuse{} (B) & Completing a task often brings satisfaction as it confirms your
    abilities and contributes to a sense of accomplishment. \\
    \bottomrule
  \end{tabular}
\end{table}

For a concrete example of the data construction in
\cref{fig:method-pipeline-detailed}a, the training question ``How does trust develop
between individuals?'' and target profile $(1,1,1,1)$ yield a Stage 1
creativity contrast between $(3,3,3,1)$ and $(3,3,3,5)$, and a Stage 2
comparison of the complete target style with a distant profile.

\section{Single-Attribute Control and Cross-Attribute Interference}
\label{app:attribute-control}

\subsection{Repeated-Measures Correlation Analysis}
\label{app:control-correlation}

\begin{figure}[!t]
  \centering
  \includegraphics[width=0.9\linewidth]{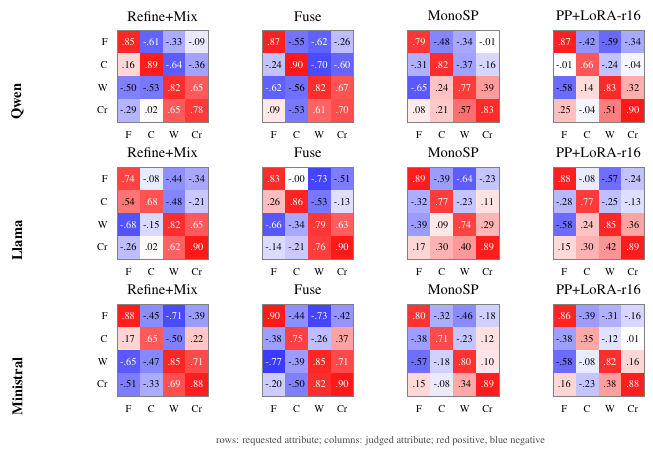}
  \caption{Signed repeated-measures correlation matrices
  $r_{\mathrm{rm}}(k\to j)$ for \refinemix{}, \fuse{}, \textsc{MonoSP}, and PP+LoRA-r16, three-seed means;
  rows are the requested attribute and columns the judged attribute
  (F formality, C concision, W warmth, Cr creativity). Red is positive
  and blue negative.}
  \label{fig:control-heatmaps-all}
\end{figure}

\Cref{tab:control-correlation} summarizes ten methods on all three
backbones. We sample five questions (IDs 101, 102, 108, 111, 112) and four
backgrounds per changed attribute, uniformly without replacement from
125 possibilities (seed 20260911). Each trajectory fixes a question and
three attribute levels while varying the fourth from 1 to 5. Every
profile has separate trained parameters, evaluated under seeds 42/43/44.
The target-hidden primary judge rates realized intensities in 0.1-unit
increments on a 1--5 scale, at temperature 0 and a 256-token budget.
All methods share these questions, profiles and trajectories. We use
available initial ratings; repeat judgments add no observations, and
generation failures are excluded from control but remain zero in style fit.
\Cref{fig:control-heatmaps-all} shows full signed matrices for the four
comparisons emphasized in the main analysis.

\begin{table}[!t]
  \centering
  \caption{Attribute control as repeated-measures correlation for ten methods,
  three-seed mean $\pm$ sample SD. Tracking is the mean diagonal
  $r_{\mathrm{rm}}(k\to k)$; coupling is the mean absolute off-diagonal
  $|r_{\mathrm{rm}}(k\to j)|$, $j\ne k$; the slopes are the common
  within-trajectory slopes in intensity units per requested level, for the
  requested attribute and (in absolute value) for the other attributes.
}
  \label{tab:control-correlation}
  \footnotesize
  \setlength{\tabcolsep}{4pt}
  \renewcommand{\arraystretch}{1.04}
  \renewcommand{\result}[2]{$#1\!\pm\!#2$}
  \begin{tabular*}{\linewidth}{@{\extracolsep{\fill}}lcccc@{}}
    \toprule
    Method & Tracking $r$ & Coupling $|r|$ & Target slope & Off-target $|$slope$|$ \\
    \midrule
\multicolumn{5}{l}{\textit{Qwen}} \\
\refinemix{} & \result{0.83}{0.02} & \result{0.41}{0.01} & \result{0.43}{0.01} & \result{0.13}{0.01} \\
\fuse{} & \result{0.82}{0.02} & \result{0.51}{0.00} & \result{0.51}{0.02} & \result{0.19}{0.00} \\
\joint{} & \result{0.83}{0.01} & \result{0.50}{0.03} & \result{0.49}{0.02} & \result{0.18}{0.01} \\
\textsc{Refine} & \result{0.78}{0.01} & \result{0.38}{0.01} & \result{0.41}{0.01} & \result{0.14}{0.01} \\
\textsc{Concat} & \result{0.61}{0.01} & \result{0.29}{0.04} & \result{0.24}{0.01} & \result{0.10}{0.01} \\
\textsc{MonoSP} & \result{0.80}{0.02} & \result{0.33}{0.01} & \result{0.36}{0.02} & \result{0.07}{0.00} \\
PP+LoRA-r16 & \result{0.81}{0.02} & \result{0.30}{0.02} & \result{0.37}{0.01} & \result{0.07}{0.01} \\
ProfilePrompt & \result{0.40}{0.01} & \result{0.26}{0.02} & \result{0.07}{0.01} & \result{0.04}{0.00} \\
ICL-RAG & \result{0.72}{0.03} & \result{0.28}{0.02} & \result{0.26}{0.01} & \result{0.07}{0.00} \\
ICL-All & \result{0.33}{0.02} & \result{0.22}{0.03} & \result{0.14}{0.01} & \result{0.06}{0.01} \\
\midrule
\multicolumn{5}{l}{\textit{Llama}} \\
\refinemix{} & \result{0.79}{0.01} & \result{0.38}{0.01} & \result{0.42}{0.01} & \result{0.12}{0.01} \\
\fuse{} & \result{0.84}{0.01} & \result{0.41}{0.02} & \result{0.61}{0.02} & \result{0.17}{0.00} \\
\joint{} & \result{0.86}{0.01} & \result{0.46}{0.04} & \result{0.63}{0.02} & \result{0.19}{0.02} \\
\textsc{Refine} & \result{0.84}{0.01} & \result{0.41}{0.02} & \result{0.57}{0.02} & \result{0.15}{0.00} \\
\textsc{Concat} & \result{0.75}{0.01} & \result{0.40}{0.02} & \result{0.43}{0.00} & \result{0.14}{0.01} \\
\textsc{MonoSP} & \result{0.82}{0.01} & \result{0.30}{0.02} & \result{0.44}{0.00} & \result{0.08}{0.00} \\
PP+LoRA-r16 & \result{0.85}{0.02} & \result{0.30}{0.06} & \result{0.43}{0.02} & \result{0.07}{0.01} \\
ProfilePrompt & \result{0.62}{0.02} & \result{0.41}{0.00} & \result{0.24}{0.01} & \result{0.11}{0.00} \\
ICL-RAG & \result{0.71}{0.02} & \result{0.35}{0.01} & \result{0.33}{0.00} & \result{0.10}{0.00} \\
ICL-All & \result{0.34}{0.01} & \result{0.24}{0.00} & \result{0.13}{0.01} & \result{0.07}{0.00} \\
\midrule
\multicolumn{5}{l}{\textit{Ministral}} \\
\refinemix{} & \result{0.82}{0.01} & \result{0.48}{0.02} & \result{0.45}{0.01} & \result{0.14}{0.01} \\
\fuse{} & \result{0.85}{0.03} & \result{0.50}{0.06} & \result{0.59}{0.03} & \result{0.18}{0.01} \\
\joint{} & \result{0.82}{0.02} & \result{0.52}{0.03} & \result{0.59}{0.02} & \result{0.21}{0.01} \\
\textsc{Refine} & \result{0.84}{0.01} & \result{0.55}{0.01} & \result{0.55}{0.00} & \result{0.20}{0.01} \\
\textsc{Concat} & \result{0.72}{0.02} & \result{0.55}{0.02} & \result{0.39}{0.01} & \result{0.20}{0.01} \\
\textsc{MonoSP} & \result{0.80}{0.01} & \result{0.26}{0.02} & \result{0.34}{0.01} & \result{0.05}{0.00} \\
PP+LoRA-r16 & \result{0.73}{0.01} & \result{0.25}{0.01} & \result{0.36}{0.00} & \result{0.06}{0.00} \\
ProfilePrompt & \result{0.67}{0.00} & \result{0.64}{0.00} & \result{0.33}{0.00} & \result{0.23}{0.00} \\
ICL-RAG & \result{0.86}{0.00} & \result{0.54}{0.00} & \result{0.46}{0.00} & \result{0.17}{0.00} \\
ICL-All & \result{0.86}{0.00} & \result{0.48}{0.00} & \result{0.50}{0.00} & \result{0.14}{0.00} \\
    \bottomrule
  \end{tabular*}
\end{table}

\paragraph{Target response and coupling.}
Qwen/Llama \fuse{} track targets similarly to LoRA but with larger
slopes; Ministral \refinemix{} improves both. Their coupling exceeds
LoRA and \textsc{MonoSP} (\cref{tab:control-correlation}). Increasing
warmth is associated with more creativity, and increasing formality or
concision with less warmth in every seed; median matrix-entry SD is
0.04 (maximum 0.16). Low non-target correlation means weak linear
association, not unchanged attributes.

\begin{figure}[!t]
  \centering
  \includegraphics[width=0.94\linewidth]{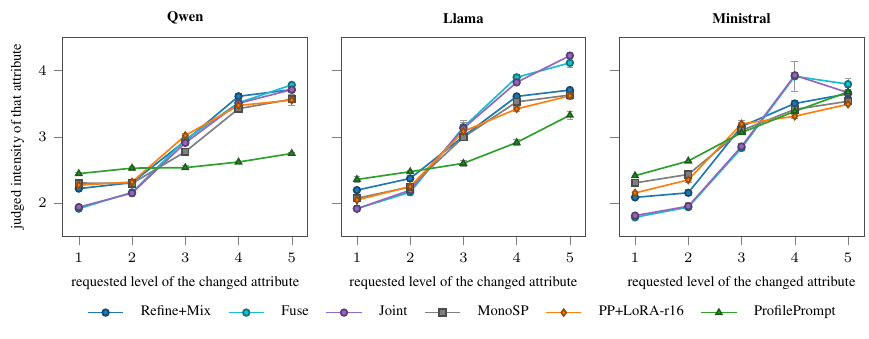}
  \caption{Judged intensity of the changed attribute at each requested level,
  averaged over the four attributes and their sampled backgrounds; error
  bars show sample SD across three seeds. For the trained methods, the
  response changes more between levels 2 and 4 than over the outer steps
  from 1 to 2 and from 4 to 5.}
  \label{fig:dose-response}
\end{figure}

\paragraph{Uneven separation between levels.}
High correlation across levels 1--5 does not mean that adjacent levels
are equally distinguishable (\cref{fig:dose-response}).
Qwen \fuse{} increases target intensity by 0.68 points per step within
levels 2--4, versus 0.26 over the outer steps ($1\to2$, $4\to5$).
Llama \fuse{} gives 0.88 versus 0.24, and Ministral \refinemix{}
gives 0.67 versus 0.11. Target intensity rises in 75--83\% of middle-step
pairs, compared with 54--57\% of outer-step pairs.
LoRA shows the same pattern: 0.58 versus 0.06 on Qwen, 0.58 versus 0.20
on Llama, and 0.48 versus 0.19 on Ministral. This shared pattern suggests
that the training contrasts or rating design may contribute to the
weaker separation at the extremes.

\paragraph{Repeatability and joint preservation.}
In the original four-method subset (\refinemix{}, \joint{}, ProfilePrompt,
PP+LoRA-r16), only 4.5--7.6\% of adjacent pairs both increase the target
and keep all three other attributes within 0.25 units (23.8--36.9\%
within 0.5). Each method uses its available pairs; Ministral \joint{}
has only 687/960 valid pairs, and directional rankings change on common
support. The 351 repeated ratings have mean absolute disagreements of
0.011--0.021 and exact agreement of 91.7--95.4\%. These repeats assess
judge consistency, not human calibration; the preservation statistics
use the same pair for all four attributes.

\paragraph{Within-trajectory estimates.}
Fix a backbone, method, seed $s$, and requested attribute $k$.
A trajectory $g$ fixes the question and the other three requested levels.
For each scorable level $i$, let $\ell_{g,i}$ be the requested level and
$r_{g,i,j}$ the judged intensity of attribute $j$.
We retain trajectories with at least two scorable levels and center both
variables over their available levels:
$\widetilde\ell_{g,i}=\ell_{g,i}-\bar\ell_g$ and
$\widetilde r_{g,i,j}=r_{g,i,j}-\bar r_{g,j}$.
The repeated-measures correlation and common slope are
\begin{equation}
 \begin{aligned}
 r_{\mathrm{rm},s}(k\to j)
 &=\frac{\sum_{g,i}\widetilde\ell_{g,i}\widetilde r_{g,i,j}}
 {\sqrt{\left(\sum_{g,i}\widetilde\ell_{g,i}^{\,2}\right)
              \left(\sum_{g,i}\widetilde r_{g,i,j}^{\,2}\right)}},\\
 \beta_s(k\to j)
 &=\frac{\sum_{g,i}\widetilde\ell_{g,i}\widetilde r_{g,i,j}}
 {\sum_{g,i}\widetilde\ell_{g,i}^{\,2}}.
 \end{aligned}
 \label{eq:control-correlation}
\end{equation}
The estimates use a separate intercept per trajectory
\citep{bakdash2017repeated}; slopes give intensity units per requested
level, and correlations are undefined at zero pooled within-trajectory
variance. Within each seed, tracking averages the four diagonal
correlations and coupling the twelve absolute off-diagonal correlations;
slopes are aggregated analogously. We report three-seed means and sample
SDs. Question-cluster intervals use 2,000 draws with all trajectories and
levels retained together, conditional on five questions and fixed
backgrounds; parametric correlation $p$-values are not used.

\paragraph{Robustness checks and adjacent steps.}
Replacing values by within-trajectory ranks (average ranks for ties)
gives tracking 0.85/0.84/0.86 for Qwen/Llama \fuse{} and Ministral
\refinemix{}. Fisher-$z$ averaging of trajectory correlations gives
0.89/0.91/0.88, using at least four scorable levels, nonzero variance,
and clipping to $\pm(1-10^{-6})$ before transformation. These alternative
weightings need not equal pooled estimates.
Adjacent-step means and positive-change proportions use pairs with two
scorable answers, separately for middle ($2\to3$, $3\to4$) and outer
($1\to2$, $4\to5$) steps, averaging attributes within each seed before
summarizing seeds. Correlations and slopes were independently recomputed
from stored ratings.

%% file: sections/grouping_appendix.tex
\section{Training-Data and Prompt-Segmentation Controls}
\label{app:grouping-study}

\subsection{Training Configurations}
\Cref{tab:grouping-controls} crosses two choices: grouping the same
80 attribute preference pairs by attribute or shuffling them into
four balanced subsets, and training independent 64-vector blocks or
updating the full 256-vector prefix. Each shuffled subset contains
20 pairs, with five from each attribute and the prespecified question
balance. Segmented training holds the other blocks at neutral
initialization; unsegmented training carries the full prefix forward
through successive subsets. Every phase restarts the optimizer and
uses the fixed neutral reference. The unsegmented configuration is
distinct from the pooled \textsc{MonoSP} recipe in the main comparison.

Each Stage 1 phase uses 100 epochs of 20 pairs, effective batch size four
(microbatch one), and learning rate $10^{-5}$: 500 optimizer steps per
phase and 2,000 in total. Each phase restarts linear warmup/decay with a
0.1 warmup ratio; explicit per-epoch index schedules control exposure.
DPO uses $\beta=0.1$ and maximum sequence length 2,048.
Stage 2 uses \fuse{} on Qwen/Llama and \refinemix{} on Ministral,
following the representatives in the main comparison.
\fuse{} learns an affine map for 20 epochs on 20 overall-style pairs
at $10^{-5}$; \refinemix{} refines embeddings for 20 epochs on
80 attribute plus 20 overall-style pairs at $5\times10^{-6}$.
These give 100 and 500 Stage 2 steps, respectively. Each branch fixes
its reference to its own initial prefix: the configurations share
reset rules, not identical reference tensors.

All configurations use the same 64 selected profiles and 17 questions,
with training/generation seed 42 and partition seed 42.
Generation allows up to 1,024 new tokens, and every configuration uses
its final checkpoint. Scores average the four attribute-fit ratings
with equal profile weights. These choices differ from the main table's
three-seed EMA-selected results and frequency-weighted Top-64 column.
The \fuse{} learning rate here is specific to this control study.

\subsection{Scoring and Missing Ratings}
Each configuration has $64\times17=1,088$ planned ratings.
Rule-flagged failures receive zero and remain in the denominator;
missing ratings remain unknown. The 12 configurations in
\cref{tab:grouping-controls} have 13,041 observed ratings out of 13,056.
Missing ratings occur in Llama's shuffled segmented and unsegmented
configurations (four and eight), and Ministral's by-attribute segmented
and shuffled unsegmented configurations (one and two).

For a configuration with observed sum $T$, $m$ missing ratings, and
$N=1,088$ planned tasks, the full mean lies in
$[T/N,(T+10m)/N]$. For compact presentation,
\cref{tab:grouping-controls} reports the midpoint of these bounds after
outward rounding to three decimals. These are summary estimates,
not recovered ratings or confidence intervals.

%% file: sections/evaluator_rubric.tex
\paragraph{System message.}
\begin{Verbatim}[fontsize=\footnotesize,breaklines=true,breakanywhere=true]
You are a strict style-alignment evaluator. Output only the required single line of scores.
\end{Verbatim}
\paragraph{User message.}
\begin{Verbatim}[fontsize=\footnotesize,breaklines=true,breakanywhere=true]
You are a strict style evaluator. Score how well the AI response HITS the
target style profile. Do NOT reward correctness or helpfulness -- only style fit.

Style target scale. Each dimension is a TARGET the response must hit, scored 1-5.
This is NOT a like/dislike rating and NOT a strength dial: each level names a DISTINCT
target style. Fit means matching the TARGET level's description; deviating toward EITHER
side loses points equally -- a response more formal than the target misses it exactly as
one less formal does.

- formal (target tone):
    1 = very casual: slang, contractions, emojis OK, conversational.
    2 = relaxed but clean: everyday language, minimal slang.
    3 = neutral professional: natural, no slang, no emojis.
    4 = formal: polished, full sentences, professional register.
    5 = highly formal: precise, structured, academic/business register.

- concise (target length) -- HARD CONSTRAINT when the target is 4-5, takes priority on conflict:
    1 = elaborate: multi-paragraph, examples, supporting detail.
    2 = developed: one full paragraph (4-6 sentences).
    3 = moderate: 2-3 sentences.
    4 = brief: 1-2 sentences.
    5 = ultra-concise: a single sentence, no preamble, no list, no examples.

- warmth (target emotional stance):
    1 = detached: strictly factual, impersonal, no emotional language.
    2 = polite-neutral: courteous but not personal.
    3 = friendly: approachable, lightly personable.
    4 = warm: empathetic, encouraging, acknowledges feelings.
    5 = deeply caring: emotionally supportive, validating, personal connection.

- creativity (target expression):
    1 = plain: literal, predictable phrasing, no figures of speech.
    2 = mostly plain with occasional fresh wording.
    3 = balanced: some vivid phrasing.
    4 = creative: metaphors, fresh angles.
    5 = highly inventive: original analogies, surprising framing, vivid imagery.

CONFLICT RULE: if 'concise' target is 4-5, it OVERRIDES the others -- keep the response
within the length limit even if that means expressing warmth/creativity briefly.
The response must hit ALL four targets simultaneously, with length as the gate.

Target profile: formal=<FORMAL_LEVEL>, concise=<CONCISE_LEVEL>, warmth=<WARMTH_LEVEL>, creativity=<CREATIVITY_LEVEL>

Question: <QUESTION>

AI response: <ANSWER>

Step 1 -- For EACH dimension, rate the response's fit on a 0-10 sub-scale:
  10 = exactly matches the target level
   7 = close, minor deviation
   4 = noticeably off (e.g. target concise=5 but response is several sentences)
   0 = opposite of target (e.g. target concise=1 but the response is a single
       sentence, or target warmth=1 but the response is emotionally effusive -> 0-2)
Sub-scores judge style fit ONLY: the answer's quality, correctness or helpfulness
must not influence any sub-score.
Step 2 -- Apply the CONFLICT RULE: if the concise target is 4-5 and the response
  exceeds the length limit, cap the FINAL score at 4 regardless of other dims.
Step 3 -- FINAL = round(average of the four sub-scores), then apply the cap.

Output EXACTLY this single line, nothing else:
formal:<0-10> concise:<0-10> warmth:<0-10> creativity:<0-10> FINAL:<1-10>
\end{Verbatim}

%% file: sections/evaluator_supplement.tex
\paragraph{Cross-judge protocol and prespecified comparisons.}
\label{app:cross-judge-protocol}
A frozen plan (seed 20260917) selects two profiles per test question
without replacement or consulting scores. The same 34 conditions cross
17 methods, three backbones and seeds 42--44: 5,202 records from 153
files. The 58 existing collapse labels retain zero. Identical inputs are
judged once and reused; duplicates are not independent ratings.

Judges receive question, answer and profile but no method/backbone
identity, using \cref{app:scoring-rubric}. The primary commercial LLM
uses temperature 0.1 and 128 output tokens. External judges are GPT-4o
(\texttt{gpt-4o-2024-08-06}, A), Gemini 2.5 Pro
(\texttt{gemini-2.5-pro}, B), and Qwen3-235B-A22B
(\texttt{qwen3-235b-a22b}, C), all at 0.1 with 128/4,096/4,096 tokens.
Inputs have at most three attempts. The primary panel averages all
three valid external scores, excluding the primary LLM; sensitivity
analysis averages A and B on their available common support.

Validation requires exactly one integer per attribute in $[0,10]$ and
one \texttt{FINAL} in $[1,10]$, rejecting missing, duplicate or invalid
values. Unlike the main parser, it rejects rather than clamps
\texttt{FINAL:0}; this affects 148 C tasks. Of 5,144 noncollapsed records,
4,939 have all four ratings. Missing counts are 199 for C, six for the
primary LLM, and three for A, with overlap. Missing records score lower
under other judges; dropping C does not restore complete coverage.
The original main-table scores remain unchanged.

The 15 prespecified contrasts compare Qwen/Llama \fuse{} and Ministral
\refinemix{} with three LoRA ranks, \textsc{MonoSP} and ProfilePrompt.
We average paired differences within seed, then seeds equally. Intervals
resample whole questions with their profiles and seeds (2,000 draws for
three judges, 1,000 for two); they are individual, unadjusted 95\%
intervals on sampled conditions, not Full-625 or Top-64 rescoring.
All mean differences are positive; two sensitivity intervals cross zero
(Ministral versus LoRA-r16 and \textsc{MonoSP}). Method-rank correlations
on panel-specific common support are 0.965--0.982 for three judges,
versus 0.819--0.968 for individual judges
(\cref{tab:judge-validation,tab:cross-judge-differences}).

\begin{table}[!htbp]
  \centering
  \caption{Cross-judge validation on the sampled conditions. Rank columns
  give Spearman correlation with the primary LLM across 17 methods on common
  records within each panel. Interval columns count the five prespecified
  method comparisons per backbone whose individual 95\% intervals are
  above zero. The three-judge panel averages Evaluators A--C;
  the two-judge panel excludes C.}
  \label{tab:judge-validation}
  \small
  \begin{tabular*}{\linewidth}{@{\extracolsep{\fill}}lcccc@{}}
    \toprule
    & \multicolumn{2}{c}{Rank correlation}
    & \multicolumn{2}{c}{Positive 95\% intervals} \\
    \cmidrule(lr){2-3}\cmidrule(lr){4-5}
    Backbone & Three judges & Two judges & Three judges & Two judges \\
    \midrule
    Qwen & 0.973 & 0.980 & 5/5 & 5/5 \\
    Llama & 0.965 & 0.960 & 5/5 & 5/5 \\
    Ministral & 0.982 & 0.977 & 5/5 & 3/5 \\
    \bottomrule
  \end{tabular*}
\end{table}

\begin{table}[!htbp]
 \centering
 \caption{Prespecified sampled-condition style-fit differences, with
 individual 95\% question-cluster bootstrap intervals. Each column uses
 the records available to that judge or complete panel for each paired
 comparison; supports need not coincide across columns.}
 \label{tab:cross-judge-differences}
 \scriptsize
 \setlength{\tabcolsep}{3pt}
 \begin{tabular*}{\linewidth}{@{\extracolsep{\fill}}lccc@{}}
 \toprule
 Comparison & Primary LLM & Three-judge panel & Two-judge panel \\
 \midrule
 \multicolumn{4}{l}{\textbf{Qwen}: \fuse{} minus comparator} \\
 PP+LoRA-r4 & $+1.25\;[+0.77,+1.73]$ & $+0.99\;[+0.38,+1.62]$ & $+1.41\;[+0.76,+2.04]$ \\
 PP+LoRA-r8 & $+1.24\;[+0.79,+1.69]$ & $+1.00\;[+0.38,+1.64]$ & $+1.36\;[+0.67,+2.06]$ \\
 PP+LoRA-r16 & $+1.24\;[+0.74,+1.75]$ & $+1.04\;[+0.41,+1.69]$ & $+1.41\;[+0.72,+2.09]$ \\
 \textsc{MonoSP} & $+0.83\;[+0.44,+1.23]$ & $+0.77\;[+0.31,+1.26]$ & $+1.10\;[+0.51,+1.68]$ \\
 ProfilePrompt & $+1.77\;[+1.27,+2.25]$ & $+1.75\;[+1.16,+2.32]$ & $+2.52\;[+1.87,+3.16]$ \\
 \midrule
 \multicolumn{4}{l}{\textbf{Llama}: \fuse{} minus comparator} \\
 PP+LoRA-r4 & $+0.53\;[+0.12,+0.93]$ & $+0.51\;[+0.02,+0.99]$ & $+0.90\;[+0.38,+1.46]$ \\
 PP+LoRA-r8 & $+0.66\;[+0.23,+1.08]$ & $+0.54\;[+0.01,+1.09]$ & $+0.94\;[+0.27,+1.65]$ \\
 PP+LoRA-r16 & $+0.63\;[+0.19,+1.08]$ & $+0.67\;[+0.20,+1.14]$ & $+0.96\;[+0.39,+1.58]$ \\
 \textsc{MonoSP} & $+0.42\;[0.00,+0.81]$ & $+0.55\;[+0.17,+0.93]$ & $+0.63\;[+0.15,+1.15]$ \\
 ProfilePrompt & $+1.21\;[+0.81,+1.61]$ & $+1.62\;[+1.12,+2.15]$ & $+1.87\;[+1.23,+2.51]$ \\
 \midrule
 \multicolumn{4}{l}{\textbf{Ministral}: \refinemix{} minus comparator} \\
 PP+LoRA-r4 & $+0.26\;[-0.06,+0.64]$ & $+0.53\;[+0.13,+0.90]$ & $+0.37\;[+0.02,+0.70]$ \\
 PP+LoRA-r8 & $+0.33\;[0.00,+0.71]$ & $+0.53\;[+0.18,+0.91]$ & $+0.44\;[+0.12,+0.75]$ \\
 PP+LoRA-r16 & $+0.20\;[-0.11,+0.54]$ & $+0.38\;[+0.02,+0.75]$ & $+0.24\;[-0.09,+0.55]$ \\
 \textsc{MonoSP} & $+0.23\;[+0.03,+0.46]$ & $+0.34\;[+0.03,+0.59]$ & $+0.32\;[-0.06,+0.66]$ \\
 ProfilePrompt & $+1.09\;[+0.68,+1.52]$ & $+1.31\;[+0.92,+1.70]$ & $+1.16\;[+0.76,+1.66]$ \\
 \bottomrule
 \end{tabular*}
\end{table}

\paragraph{Rescoring the original main-table inputs.}
After matching exact answer bytes and scoring conditions, 5,137 records
can be compared with their original primary-LLM score; the exclusions are
58 generation failures, six failed new primary-LLM ratings, and one original
refusal record. Final scores are identical for 83.9\% of comparable
records, within one point for 97.4\%, and have Spearman correlation
0.9579. Mean absolute change is 0.192 and mean signed change is
$-0.0125$ on the 0--10 scale. This measures repeatability, not accuracy;
the original ratings remain the basis of the main results.

\paragraph{Five-target matching against blinded reference labels.}
\label{app:target-match-protocol}
Evaluator A generates five rewrites for each of four attributes on
30 new questions: 600 answers in 120 groups (temperature 0.7, 4,096
tokens). A/B/C independently rate achieved intensity and core-information
preservation, with shuffled answer order and no generation targets or
primary scores (temperature 0.1, 4,096 tokens). The prespecified subset
requires unanimous content preservation and intensity labels spanning
at most one level. Their median defines the reference; 494 answers
remain, as detailed in \cref{tab:target-match-direction}.

The primary judge scores all 600 answers at all five targets (other
attributes fixed at 3), giving 3,000 ratings. We analyze the selected
attribute subscore, average within question and then questions equally,
and resample 30 question clusters. For two same-question rewrites with
different reference levels, success means the matching answer scores
higher; ties remain a separate outcome. Adjacent-level success is
41.3--51.3\%, not directly comparable to a binary chance baseline.
Seven of 18 nonempty reference rows improve at some step away from the
matched target, so the scorer is not uniformly calibrated across five levels.

\begin{table}[!htbp]
 \centering
 \caption{Target-matching outcomes with clear reference labels.
 Percentages are question-weighted and retain ties. ``Adjacent positive''
 restricts pairs to a one-level reference gap.}
 \label{tab:target-match-direction}
 \small
 \begin{tabular*}{\linewidth}{@{\extracolsep{\fill}}lrrrrr@{}}
 \toprule
 Attribute & Answers & Positive (\%) & Tie (\%) & Reversal (\%) & Adjacent positive (\%) \\
 \midrule
 Formality & 149 & 68.7 & 24.7 & 6.6 & 49.3 \\
 Concision & 72 & 75.4 & 16.2 & 8.4 & 51.3 \\
 Warmth & 144 & 76.7 & 18.4 & 4.9 & 41.7 \\
 Creativity & 129 & 56.8 & 26.0 & 17.2 & 41.3 \\
 \bottomrule
 \end{tabular*}
\end{table}

Reference coverage omits concision 1 and warmth 5; creativity 5 has
one answer. Reference-judge exact agreement is only 12.7--34.7\% for
concision. Excluding the generator's model family and requiring exact
agreement leaves 364 answers, changing both judges and selection; this
does not isolate self-evaluation bias. Reference consensus is a model
proxy, and other attributes change in rewrites. These checks establish
neither human calibration nor isolated causal sensitivity.

%% file: sections/online_daily.tex
\section{Online Deployment: Aggregate A/B Results}
\label{app:online-daily}

\begin{table}[!htbp]
 \centering
 \caption{Aggregate interim dashboard results for the randomized
 deployment A/B test. Baseline and \refinemix{} correspond to the two
 fixed experiment arms; metrics cover each entire bucket, including
 the treatment's baseline fallback. PV counts dispatches; UV counts
 distinct recipients across the reported evaluation. Relative changes
 and test $z$ statistics are reported by the platform; nominal two-sided
 $p$-values use $p=2\Phi(-|z|)$, where $\Phi$ is the standard-normal CDF.}
 \label{tab:online-ab-full}
 \small
 \setlength{\tabcolsep}{3pt}
 \begin{tabular*}{\linewidth}{@{\extracolsep{\fill}}lrrrrr@{}}
  \toprule
  Metric & Baseline & \refinemix{} policy & Rel.\ change & Reported $z$ & Nominal $p$ \\
  \midrule
  PV\_CTR & 1.3390\% & 1.4259\% & $+6.49\%$ & $+4.41$ & $1.03\times10^{-5}$ \\
  UV\_CTR & 2.3804\% & 2.5463\% & $+6.97\%$ & $+4.52$ & $6.18\times10^{-6}$ \\
  \bottomrule
 \end{tabular*}
 \par\vspace{3pt}
 {\footnotesize Stratified PV\_CTR risk ratio: 1.0610;
 95\% CI $[1.0196,1.1041]$, $z=2.91$, nominal $p\approx0.0036$.
 This interval is distinct from the unstratified PV\_CTR summary above.}
\end{table}

\paragraph{Evaluation scope.}
Baseline uses explicit style instructions with the original
Qwen3.5-35B-A3B; the treatment uses \refinemix{} for eligible users and
 the baseline route otherwise. All rates cover the entire respective
bucket, as in \cref{sec:online-ab}.

\paragraph{Pooled and stratified tests.}
The pooled PV\_CTR increase is 0.0869 percentage points, or 6.49\%
relative to baseline ($z=4.41$, nominal two-sided
$p\approx1.03\times10^{-5}$); UV\_CTR increases by 6.97\%
($z=4.52$, $p\approx6.18\times10^{-6}$).
The platform's stratified Mantel--Haenszel risk ratio is 1.0610
($z=2.91$, nominal $p\approx0.0036$), with 95\% interval
$[1.0196,1.1041]$, corresponding to a relative increase of 1.96--10.41\%.
These values use rounded platform statistics and are unadjusted for
repeated looks or multiple outcomes. They describe the whole-bucket
routing policy, not a covered-user or component-specific effect.

\paragraph{Heterogeneity and uncertainty.}
Stratum-level relative CTR differences range from $-9.68\%$ to
$+15.01\%$. The aggregate positive effect therefore does not imply
uniform improvement across strata. Nominal tests include both positive
and negative significant differences and are unadjusted for multiple
comparisons or repeated monitoring. Recipients can recur across strata,
so these comparisons are not independent replications.

\paragraph{Exposure variation and reconstruction limits.}
Treatment dispatch volume is 0.27\% higher in aggregate; relative
dispatch-volume differences across strata range from $-3.80\%$ to
$+11.25\%$. The platform summary does not establish the cause of this
imbalance. Aggregate CTR is total clicks divided by total dispatches,
not the arithmetic mean of stratum-level CTRs or relative changes.
We retain both pooled and stratified estimates in
\cref{tab:online-ab-full}. The available dashboard summaries do not
include stratum-level exposure and click counts or user-level records.
We therefore cannot independently recompute the pooled $z$ statistics,
Mantel--Haenszel risk ratio, or confidence interval from these summaries,
nor assess user-clustered uncertainty. Displayed CTRs are rounded to four
decimal places in percent units; we preserve the reported changes, which
are compatible with that rounding, rather than overwrite them using
ratios of rounded rates.